\pdfoutput=1
\def\RefSiftWithAppendix{1}
\documentclass[letterpaper]{article} 
\usepackage{aaai2027}
\usepackage[hyphens]{url}  
\usepackage{graphicx} 
\usepackage{natbib}  
\usepackage{caption} 
\usepackage{amsmath}
\usepackage{amssymb}
\usepackage{booktabs}
\usepackage{multirow}
\usepackage[percent]{overpic}
\newcommand{\realSceneCount}{15}
\newcommand{\realIndoorCount}{13}
\newcommand{\realOutdoorCount}{2}
\newcommand{\realTestCount}{\number\numexpr14*\realSceneCount\relax}
\newcommand{\realPsnrWins}{13}
\newcommand{\realLumDenseGain}{4.33}
\newcommand{\realLitaDenseGain}{6.03}
\newcommand{\realLumNativeGain}{2.61}
\newcommand{\realLitaNativeGain}{5.64}
\newcommand{\realOurs}[1]{#1{21.65}{0.874}{0.245}}
\newcommand{\realLum}[1]{#1{19.04}{0.857}{0.272}}
\newcommand{\realLumDense}[1]{#1{17.32}{0.841}{0.304}}
\newcommand{\realLitaDense}[1]{#1{15.62}{0.780}{0.390}}
\newcommand{\realLita}[1]{#1{16.01}{0.754}{0.325}}
\newcommand{\meanCols}[3]{#1 & #2 & #3}
\newcommand{\meanBest}[3]{\textbf{#1} & \textbf{#2} & \textbf{#3}}
\newcommand{\meanNext}[3]{\underline{#1} & \underline{#2} & \underline{#3}}
\newcommand{\meanCell}[3]{#1/#2/#3}
\newcommand{\meanBestCell}[3]{\textbf{#1/#2/#3}}
\newcommand{\realCaptureRows}{%
01 Sofa & 13.50/0.704/0.607 & 14.75/0.683/0.541 & 16.97/0.722/0.479 & 17.55/0.719/0.493 & \textbf{19.70}/\textbf{0.789}/\textbf{0.455} \\
02 Platform cart & 12.22/0.747/0.510 & 7.34/0.446/0.707 & 15.08/0.805/0.378 & 15.81/\textbf{0.853}/\textbf{0.287} & \textbf{17.32}/0.814/0.352 \\
03 Armchair & 20.15/\textbf{0.899}/0.236 & 16.64/0.833/0.293 & 16.95/0.844/0.348 & 17.47/0.851/0.309 & \textbf{21.26}/0.889/\textbf{0.233} \\
04 Pink mug & 15.57/0.825/0.238 & 19.44/0.818/0.248 & 18.59/0.854/0.258 & 18.48/0.848/0.247 & \textbf{21.98}/\textbf{0.880}/\textbf{0.203} \\
05 Clear container & 18.24/0.871/0.287 & 22.01/0.879/0.262 & 22.02/0.871/0.287 & 22.02/\textbf{0.889}/\textbf{0.256} & \textbf{23.45}/0.877/0.284 \\
06 Black office chair & 17.80/0.767/0.296 & 16.14/0.672/\textbf{0.238} & 17.79/0.787/0.344 & 18.04/\textbf{0.805}/0.274 & \textbf{19.99}/0.795/0.300 \\
07 Keyboard (case) & 23.89/0.901/0.139 & 17.51/0.797/0.197 & 21.70/0.894/0.128 & 20.82/0.868/0.179 & \textbf{26.13}/\textbf{0.926}/\textbf{0.097} \\
08 Keyboard (box) & 22.53/0.932/0.132 & 16.14/0.837/0.184 & 15.76/0.834/0.234 & 7.91/0.532/0.714 & \textbf{26.73}/\textbf{0.941}/\textbf{0.097} \\
09 E-bicycle (snow) & 17.99/0.891/0.266 & 16.19/0.823/\textbf{0.251} & 16.09/0.852/0.344 & 13.25/0.805/0.414 & \textbf{21.78}/\textbf{0.897}/0.268 \\
10 Trash bins (snow) & 19.49/0.890/0.258 & 7.29/0.523/0.747 & 15.87/0.858/0.328 & 15.48/0.854/0.323 & \textbf{22.95}/\textbf{0.892}/\textbf{0.244} \\
11 Black leather chair & 20.53/\textbf{0.886}/0.221 & 17.52/0.797/\textbf{0.207} & 15.92/0.854/0.298 & 15.89/0.866/0.233 & \textbf{20.62}/0.869/0.269 \\
12 Office cabinet & \textbf{22.48}/0.894/\textbf{0.154} & 17.07/0.769/0.225 & 15.33/0.859/0.271 & 8.76/0.561/0.717 & 21.03/\textbf{0.911}/0.158 \\
13 Keyboard (mouse) & 21.89/\textbf{0.909}/0.150 & 17.31/0.831/0.171 & 17.43/0.889/0.142 & 8.30/0.559/0.656 & \textbf{22.61}/0.907/\textbf{0.113} \\
14 Basketball & 18.76/0.875/0.372 & 18.21/0.846/0.351 & 20.04/\textbf{0.904}/\textbf{0.276} & 20.46/0.893/0.308 & \textbf{21.02}/0.861/0.348 \\
15 Executive chair & \textbf{20.58}/0.862/\textbf{0.220} & 16.63/0.756/0.247 & 14.21/0.793/0.443 & 14.09/0.792/0.437 & 18.16/\textbf{0.867}/0.257 \\
}

\newcommand{\suppref}[2]{\ifdefined\RefSiftWithAppendix\ref{#1}\else#2\fi}

\title{RefSift-GS: Reference Sifting in 3D Gaussian Splatting for Novel View Synthesis Under Challenging Illumination}
\pdfglyphtounicode{ij}{0069 006A}
\author{
    Qinghua Zhang\textnormal{\textsuperscript{1,2}},
    Bing Li\textnormal{\textsuperscript{3}}\corresponding,
    Tong Jin\textnormal{\textsuperscript{1,2}},
    Haiguang Wang\textnormal{\textsuperscript{1,2}},\\
    Jingzheng Li\textnormal{\textsuperscript{4}},
    Sean Du\textnormal{\textsuperscript{3}},
    Wuqi Wang\textnormal{\textsuperscript{5}},
    Yunpeng Liu\textnormal{\textsuperscript{2}}
}
\affiliations{
    \textsuperscript{1}University of Chinese Academy of Sciences, Beijing, China\\
    \textsuperscript{2}Shenyang Institute of Automation, Chinese Academy of Sciences, Shenyang, China\\
    \textsuperscript{3}Nanyang Technological University, Singapore\\
    \textsuperscript{4}Zhongguancun Laboratory, Beijing, China\\
    \textsuperscript{5}School of Information Engineering, Chang'an University, Xi'an, China\\
    zhangqinghua@sia.cn, bing.li@ntu.edu.sg
}

\begin{document}

\maketitle
\begin{abstract}
Novel view synthesis under challenging illumination faces conflicting supervision: challenging-light observations provide incomplete or inconsistent appearance cues, whereas separately captured, pose-aligned, normally exposed references offer complementary appearance information but may contain mismatched content. Dense reference supervision can therefore imprint reference-only content, such as occluders, transient objects, or local scene changes, into the shared Gaussian representation. We formulate this problem through a latent clean-reference risk that accounts for the unknown spatial validity of reference supervision and propose RefSift-GS, which sifts reference supervision in both image and Gaussian spaces. RefSift-GS consists of two components: (1) RefGuard combines a quantile-adaptive RGB residual, semantic consistency from frozen DINOv2 features, and reference-level calibration to estimate pixel reliability; and (2) PG-Trust uses high- and low-reliability pixels identified by RefGuard as supervision seeds for per-Gaussian trust values, which are rendered into a cross-view trust field to consolidate evidence and conservatively attenuate supervision only where RefGuard remains uncertain. We use the resulting reliability to weight the pixelwise reconstruction term and construct a stop-gradient replacement target without modifying the base renderer. Experiments on LOM, Mip-NeRF360-varying, and our real-world handheld dataset RealRef-15 show that RefSift-GS outperforms input-matched dense-reference baselines under controlled and physical contamination while remaining comparable to dense supervision on clean references.
\end{abstract}

\begin{links}
    \link{Code \& Data}{https://github.com/Tsinghua9/RefSift-GS}
\end{links}
\section{Introduction}
\label{sec:introduction}

Novel view synthesis under challenging illumination reconstructs a scene from posed images captured under low light, overexposure, or varying exposure. Our goal is to render novel views with a canonical, normally exposed appearance. Such observations provide incomplete or inconsistent appearance supervision. Such unreliability is problematic for 3D Gaussian Splatting (3DGS) because appearance parameters are stored in Gaussian primitives shared across views~\citep{kerbl20233dgaussian}. Optimizing against unreliable observations can embed illumination artifacts in the scene representation and propagate them to novel-view renderings.

\begin{figure*}[t]
\centering
\includegraphics[width=\textwidth,trim=41 146 41 147,clip]{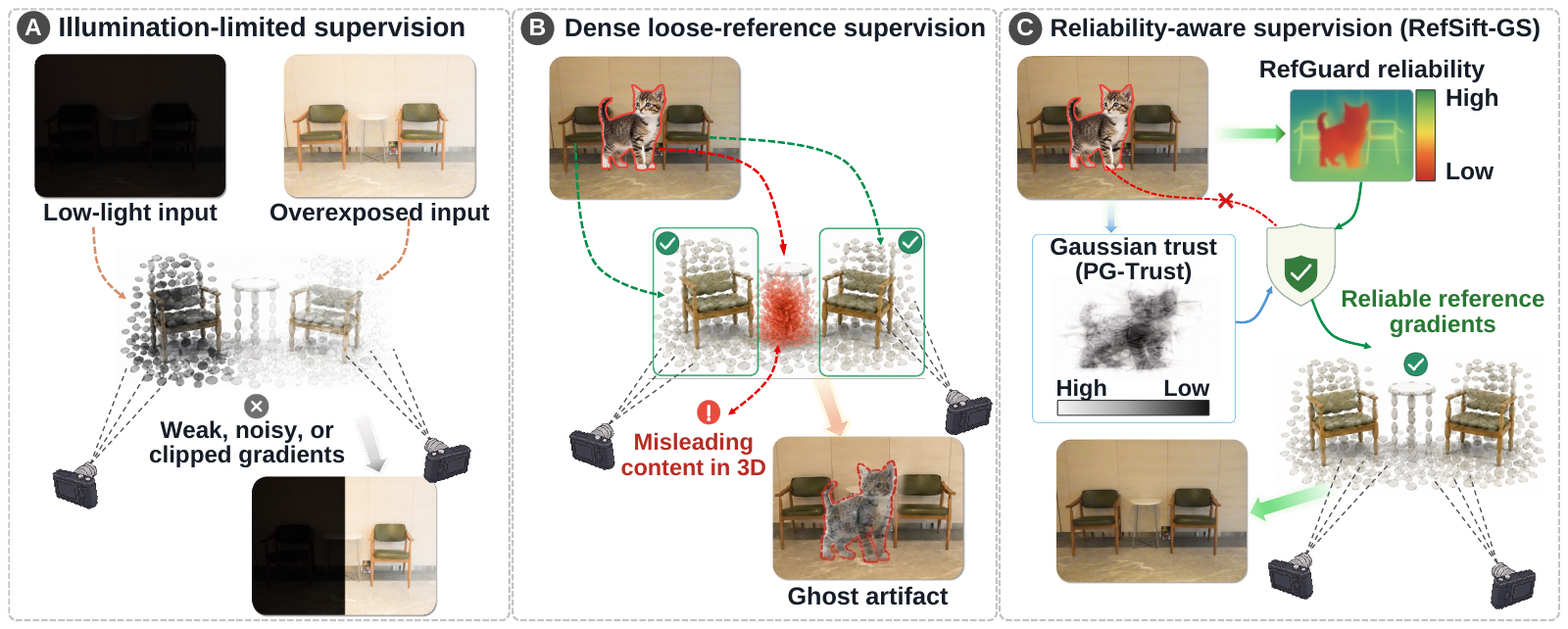}
\caption{The dilemma of pose-aligned reference supervision. Challenging-light observations provide incomplete appearance cues, whereas dense supervision from content-inconsistent references injects misleading gradients. RefSift-GS sifts reference supervision in image and Gaussian spaces. Gaussian scenes are schematic; images and reliability maps are from LOM.}
\label{fig:motivation}
\end{figure*}

Existing methods address challenging illumination through appearance modeling, RAW-domain reconstruction, physical priors, illumination fields, or view-adaptive enhancement~\citep{martinbrualla2021nerfw,mildenhall2022rawnerf,cui2024alethnerf,ye2024gaussianindark,zhang2024darkgs,zhou2025litags,sun2025llgaussian,cui2025luminancegs}. A separately acquired, pose-aligned, normally exposed reference can provide complementary appearance information. For example, when a fixed camera revisits a scene under low light, an earlier normally exposed image supplies appearance cues while the current observation determines which objects belong in the reconstruction. However, pose alignment does not ensure content consistency. Dense reference supervision uses every reference pixel in the reconstruction objective, including pixels depicting occluders, transient objects, moved objects, or local scene changes. The resulting gradients can imprint this reference-only content into the shared Gaussian representation, as illustrated in Figure~\ref{fig:motivation}. The key question is therefore where the reference can be trusted.

A normally exposed reference may provide valid supervision in some regions but not others. We formalize learning from such references using a \emph{latent clean-reference risk} that accounts for spatially varying validity. For each image location, an unobserved binary variable indicates whether the reference and the challenging-light observation depict the same static scene content at that location. Estimating this validity poses two challenges. First, illumination differences and content mismatches can both produce large RGB residuals. Second, independent per-view estimates do not exploit cross-view evidence from shared Gaussians.

We introduce \textbf{RefSift-GS}, which first estimates pixel-level reference reliability and then consolidates reliability evidence across views. Reference Guard (\textbf{RefGuard}) combines RGB residuals with a quantile-adaptive threshold, semantic consistency from frozen DINOv2 features~\citep{oquab2024dinov2}, and reference-level calibration to estimate pixel reliability. Per-Gaussian Reference Trust (\textbf{PG-Trust}) learns a trust value for each Gaussian using pixels that RefGuard assigns high or low reliability in different training views. Rendering these values with the same splatting operator produces a trust field for the current view. PG-Trust uses this field to attenuate supervision only where RefGuard is uncertain and visible geometry supports the trust estimate. We use the final reliability to weight the pixelwise reconstruction term and construct a stop-gradient replacement target. These reliability modules are used only during training.

Our main contributions are:
\begin{itemize}
    \item We identify a failure mode of pose-aligned reference supervision under challenging illumination and formulate a latent clean-reference risk that accounts for the spatially varying validity of reference supervision.
    \item We propose RefSift-GS, combining RefGuard for pixel-level reference reliability, PG-Trust for conservative cross-view refinement, and reliability-guided reference supervision.
    \item We introduce \textbf{RealRef-15}, a real-world handheld dataset of \realSceneCount{} indoor and outdoor scenes with physical occluders, and demonstrate consistent gains over native low-light and input-matched dense-reference baselines across LOM, Mip-NeRF360-varying, and RealRef-15.
\end{itemize}

\begin{figure*}[t]
    \centering
    \includegraphics[width=\textwidth,trim=41 137 41 137,clip]{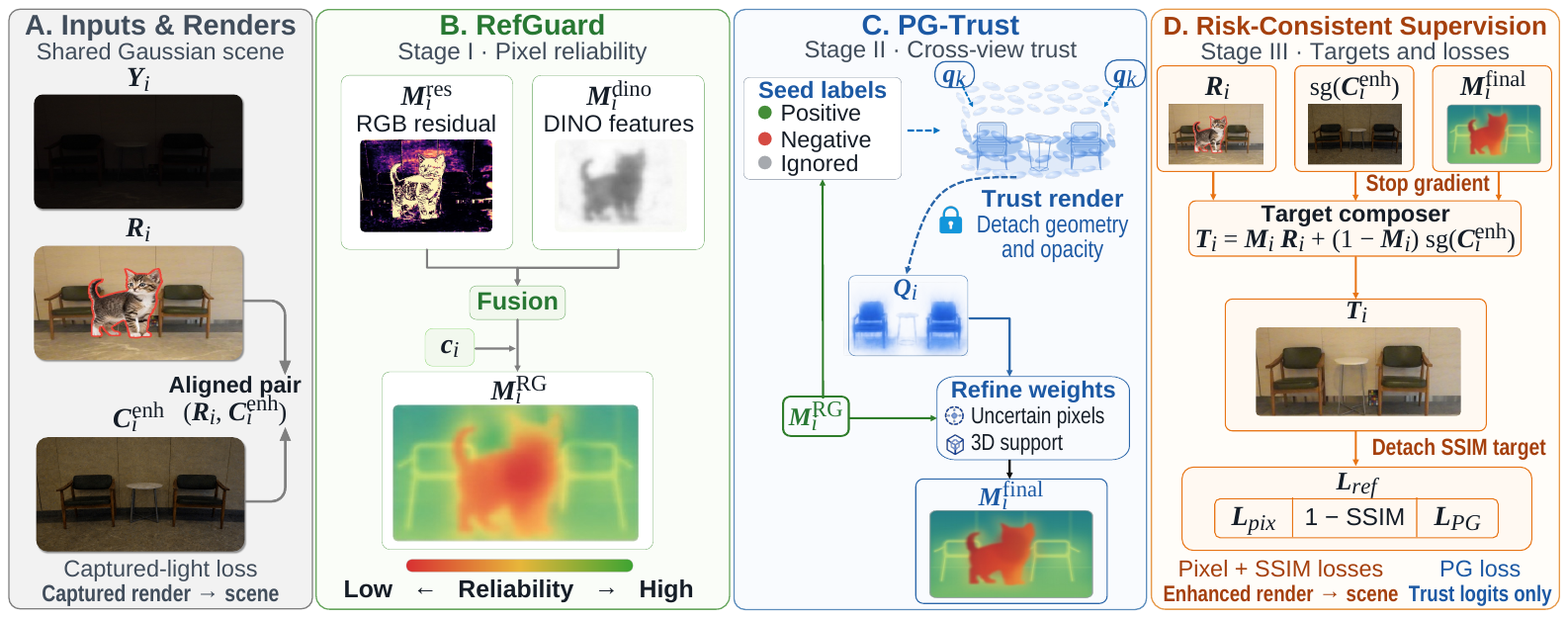}
    \caption{RefGuard estimates pixel reliability from RGB residuals, frozen DINO features and reference-level calibration. Confident pixels supervise per-Gaussian trust $q_k$ with geometry and opacity detached. PG-Trust downweights only uncertain pixels with geometric support. The detached weights $M_i=M_i^{\mathrm{final}}$ guide the pixel loss and SSIM target $T_i$.}
    \label{fig:method}
\end{figure*}

\section{Related Work}

\noindent\textbf{Novel view synthesis under challenging illumination.} Standard NeRF and 3DGS reconstruct scenes by matching rendered images to posed observations~\citep{mildenhall2020nerf,kerbl20233dgaussian}. Under challenging illumination, sensor noise, saturation, and exposure variation make this supervision incomplete or inconsistent. Radiance-field methods model image-dependent appearance and transient content, reconstruct HDR radiance from noisy RAW or multi-exposure inputs, or jointly enhance and reconstruct low-light scenes~\citep{martinbrualla2021nerfw,mildenhall2022rawnerf,cui2024alethnerf,wang2023llnerf,huang2022hdrnerf,kim2022hdrplenoxels}. Related 3DGS methods address camera-response variation, illumination changes, RAW degradation, and HDR reconstruction~\citep{ye2024gaussianindark,zhang2024darkgs,jin2024le3d,li2024raw3dgs,wu2024hdrgs}. LITA-GS and LL-Gaussian use physical, structural, or diffusion priors, while Luminance-GS generates pseudo-enhanced targets with view-adaptive luminance curves~\citep{zhou2025litags,sun2025llgaussian,cui2025luminancegs}. The reconstruction methods above mainly derive appearance supervision from the captured observations. In contrast, we use an independently captured, pose-aligned, normally exposed reference whose appearance is useful but whose content may be locally inconsistent.

\noindent\textbf{Robust reconstruction under distractors.} Real-world image collections often contain transient objects, occluders, and local scene changes. NeRF methods handle these distractors through learned visibility, robust losses, or uncertainty-guided suppression~\citep{chen2022hanerf,sabour2023robustnerf,ren2024nerfonthego}. 3DGS methods model transient content, delay densification, progressively filter inconsistent signals, exploit training dynamics, or enforce consistency between parallel 3DGS models~\citep{zhang2024gsw,fu2025robustsplat,seo2026pdfgs,markin2024t3dgs,li2025asymgs}. SU-RGS combines geometric and semantic cues to estimate transient uncertainty~\citep{zhang2025surgs}. SpotLessSplats couples pretrained visual features with robust optimization~\citep{sabourgoli2024spotlesssplats}, while \citet{prabakaran2026semanticguided} accumulate Gaussian-level category evidence for transient removal. These methods model, remove, or downweight distractors in reconstruction inputs. Our problem instead concerns invalid regions in an auxiliary target. The reference may remain useful overall while containing local content absent from the corresponding challenging-light observation.

\noindent\textbf{Uncertainty estimation and persistent 3D attributes.} Related methods estimate uncertainty in learned 3D scene representations. Bayes' Rays provides post-hoc spatial uncertainty for pretrained radiance fields, while WildGaussians uses a DINO-based uncertainty predictor to suppress occluders despite appearance changes~\citep{goli2024bayesrays,kulhanek2024wildgaussians}. Hui et al. jointly model corruption-driven and information-limited uncertainty using optimization gradients and Gaussian geometry~\citep{hui2026jointuncertainty}. A complementary line distills per-view descriptors or identities into persistent NeRF feature fields or Gaussian attributes that can be rendered across views~\citep{kobayashi2022dff,zhou2024feature3dgs,guo2026semanticgaussians,ye2024gaussiangrouping}. These works quantify reconstruction uncertainty or encode persistent visual or semantic attributes rather than determine the validity of auxiliary reference supervision. RefSift-GS instead estimates pixel-level reference reliability from photometric residuals and frozen DINOv2 features~\citep{oquab2024dinov2}, then consolidates this evidence as persistent per-Gaussian trust values. Rendering these values produces a view-specific trust field used only to attenuate auxiliary reference supervision, not to prune geometry or encode semantics.

\section{Method}

\subsection{Problem Setup and Overview}
For each camera pose $i$, we are given a challenging-light observation $Y_i$
and a separately captured, pose-aligned reference $R_i$ under normal exposure.
Although the two images share the same viewpoint, $R_i$ may contain occluders,
transient objects, or local scene changes absent from $Y_i$. Directly
supervising the enhanced rendering with $R_i$ can therefore imprint mismatched
reference content into the Gaussian representation. Our problem is to identify
which regions of $R_i$ provide valid supervision for recovering a canonical,
normally exposed appearance. For independently captured handheld trajectories, we register the observation and reference cameras in a common COLMAP frame so that each observation and each reference supervises a render at its own registered pose.

The underlying dual-output 3DGS pipeline renders a captured-light image
$C_i^{\mathrm{cap}}$ and an enhanced image $C_i^{\mathrm{enh}}$. RefSift-GS
changes only how $R_i$ supervises $C_i^{\mathrm{enh}}$; it introduces neither
a separate scene representation nor a modified splatting operator.

As summarized in Figure~\ref{fig:method}, the method first estimates pixel-level reference reliability with RefGuard. High- and low-reliability RefGuard regions then supervise a trust scalar attached to each Gaussian, and the rendered PG-Trust field conservatively refines pixels that remain ambiguous. The resulting reliability map is used to construct the enhanced target and its training loss. The reference, frozen feature extractor, and trust field are used only during training. Novel views are rendered directly from the enhanced branch without a reference image or an additional inference module.

\subsection{Latent Clean-Reference Risk}
Let $X_i(u) \in [0,1]^3$ denote the latent canonical appearance of the scene point visible at pixel $u$ in view $i$. A normally exposed reference can reveal information that is poorly observed in $Y_i$, but pose alignment does not guarantee that it observes the same scene content. We model $R_i$ as
\begin{equation}
\label{eq:reference_model}
    R_i(u) =
    Z_i(u) X_i(u)
    + \left(1-Z_i(u)\right) O_i(u)
    + \eta_i(u).
\end{equation}
In Eq.~\ref{eq:reference_model}, $Z_i(u) \in \{0,1\}$ indicates whether the reference pixel observes the same static scene content as $Y_i$, $O_i(u)$ denotes an occluder or mismatched content, and $\eta_i$ is acquisition noise. The desired target is $X_i$, but $R_i(u)$ provides valid supervision only when $Z_i(u)=1$.

Dense reference supervision is therefore unsafe: it provides a valid target when $Z_i(u)=1$, but pushes the enhanced render toward $O_i(u)$ otherwise. The corresponding normalized clean-reference risk is
\begin{equation}
\label{eq:clean_reference_risk}
    \mathcal{R}_{\mathrm{clean}}
    =
    \frac{\sum_u Z_i(u)\,
    \rho\!\left(C_i^{\mathrm{enh}}(u), R_i(u)\right)}
    {\sum_u Z_i(u)+\epsilon}.
\end{equation}
Here $\rho$ is a per-pixel appearance discrepancy, $\epsilon>0$ is a small numerical stabilizer, and the normalization in Eq.~\ref{eq:clean_reference_risk} prevents the loss scale from being determined by the number of valid pixels. Since $Z_i$ is unobserved, RefSift-GS estimates a soft reliability weight $M_i(u)\in[0,1]$ from $C_i^{\mathrm{enh}}$ and $R_i$. A larger value lets the reference contribute more strongly, whereas a smaller value attenuates its gradient. Thus, $M_i(u)$ is a posterior-inspired surrogate for $P(Z_i(u)=1\mid C_i^{\mathrm{enh}},R_i)$, not a calibrated probability or a ground-truth segmentation mask. RefGuard and PG-Trust construct this weight from complementary per-view and cross-view evidence.

\subsection{RefGuard: Pixel-Level Reference Guard}
RefGuard estimates pixel reliability from complementary photometric and semantic consistency. For each pixel, we compute the detached RGB discrepancy $d_i(u)=\frac{1}{3}\lVert C_i^{\mathrm{enh}}(u)-R_i(u)\rVert_1$. Its image-wise $q$-quantile defines an adaptive residual threshold for the current render--reference pair. A descending sigmoid around this threshold maps the discrepancy to $M_i^{\mathrm{res}}(u)\in[w_{\min},1]$: pixels below the quantile remain active, while larger residuals are smoothly attenuated. Relative calibration is important at early iterations, when even valid reference regions can differ substantially from the incomplete enhanced render.

Photometric disagreement alone cannot distinguish content changes from illumination-dependent color errors. We therefore extract frozen DINOv2 patch features~\citep{oquab2024dinov2} from $C_i^{\mathrm{enh}}$ and $R_i$, compute their cosine similarity, and bilinearly upsample it to a per-pixel map $s_i(u)$ over the valid image domain $\Omega_i$. A soft threshold maps it to the semantic reliability $M_i^{\mathrm{dino}}(u)\in[w_{\min},1]$. The feature extractor and both reliability cues are detached from reconstruction optimization, so RefGuard acts as a training-weight construction rather than a jointly learned predictor. We fuse the two maps with a tempered product:
\begin{equation}
\label{eq:refguard_fusion}
    M_i^{\mathrm{soft}}(u)
    =
    \max\!\left\{w_{\min},
    M_i^{\mathrm{dino}}(u)
    \left(M_i^{\mathrm{res}}(u)\right)^{\gamma}\right\}.
\end{equation}
In Eq.~\ref{eq:refguard_fusion}, the exponent $\gamma$ controls the influence of photometric discrepancy; choosing $\gamma<1$ prevents RGB differences from dominating the semantic cue. The floor $w_{\min}$ avoids eliminating supervision entirely in uncertain regions.

A globally compatible reference should remain nearly fully active, whereas a suspicious reference requires local filtering. We compute the mean DINOv2 similarity $\bar{s}_i=|\Omega_i|^{-1}\sum_{u\in\Omega_i}s_i(u)$ and define a reference-level calibration coefficient
$c_i=\sigma((\tau_{\mathrm{cal}}-\bar{s}_i)/\beta_{\mathrm{cal}})$. The calibrated RefGuard reliability is
\begin{equation}
\label{eq:refguard_calibration}
    M_i^{\mathrm{RG}}(u)
    =
    (1-c_i) + c_i M_i^{\mathrm{soft}}(u).
\end{equation}
When the reference and render are globally consistent, $c_i$ is small and Eq.~\ref{eq:refguard_calibration} keeps $M_i^{\mathrm{RG}}$ close to one. As their global consistency decreases, $c_i$ increases and activates the local DINOv2--residual evidence. This image-level interpolation prevents local render imperfections from weakening a reference that remains globally compatible.

\newcommand{\lommaintable}{%
\centering
\scriptsize
\setlength{\tabcolsep}{1.3pt}
\renewcommand{\arraystretch}{1.05}
\begin{tabular*}{\columnwidth}{@{\extracolsep{\fill}}c|l|ccc|ccc@{}}
\toprule
\multicolumn{1}{c}{} & \multirow{2}{*}{Method}
& \multicolumn{3}{c}{\textbf{Low light}}
& \multicolumn{3}{c}{\textbf{Overexposure}} \\
\cmidrule(lr){3-5}\cmidrule(lr){6-8}
\multicolumn{1}{c}{} & & PSNR$\uparrow$ & SSIM$\uparrow$ & LPIPS$\downarrow$
& PSNR$\uparrow$ & SSIM$\uparrow$ & LPIPS$\downarrow$ \\
\midrule
\multirow{4}{*}{\rotatebox{90}{\textbf{Native}}}
& 3DGS & 6.88 & 0.157 & 0.662 & 9.64 & 0.726 & 0.392 \\
& Aleth-NeRF & 19.87 & 0.754 & 0.417 & 18.09 & 0.745 & 0.488 \\
& Luminance-GS & 18.20 & 0.802 & 0.289
& \underline{20.21} & \underline{0.845} & \textbf{0.213} \\
& LITA-GS & \underline{20.44} & 0.799 & \underline{0.266}
& 18.42 & 0.747 & 0.344 \\
\midrule
\multirow{4}{*}{\rotatebox{90}{\textbf{Matched}}}
& 3DGS$^\dagger$ & 18.06 & 0.773 & 0.286
& 18.06 & 0.773 & 0.286 \\
& Luminance-GS$^\dagger$ & 20.10 & \underline{0.809} & 0.271
& 19.62 & 0.809 & 0.274 \\
& LITA-GS$^\dagger$ & 18.48 & 0.722 & 0.343
& 18.45 & 0.698 & 0.329 \\
& \textbf{RefSift-GS} & \textbf{23.62} & \textbf{0.854} & \textbf{0.231}
& \textbf{23.10} & \textbf{0.858} & \underline{0.234} \\
\bottomrule
\end{tabular*}
\caption{Mean results on five LOM scenes. Native methods use their original
supervision, whereas Matched methods receive identical Mild contaminated
references. $\dagger$ denotes direct retraining on these references without
reliability sifting. Bold and underlined entries indicate the best and
second-best results, respectively. For RefSift-GS, we select the best PSNR per scene across runs and 5k/7k/10k checkpoints on the same held-out views used for reporting. Appendix Table~\suppref{tab:supp_residual_trimming}{H.1} evaluates these runs at 10k.}
\label{tab:lom_main_new}
}

\newcommand{\mipmaintable}{%
\centering
\normalsize
\setlength{\tabcolsep}{10.8pt}
\renewcommand{\arraystretch}{1.00}
\begin{tabular}{@{\hspace{2pt}}c@{\hspace{5pt}}|l|c|c|c|c@{\hspace{3pt}}}
\toprule
\multicolumn{1}{c}{} & Method & \textbf{\textit{bicycle}} & \textbf{\textit{garden}} & \textbf{\textit{counter}} & \textbf{Mean} \\
\midrule
\multirow{6}{*}[0.1ex]{\rotatebox[origin=c]{90}{\scriptsize\textbf{Native}}}
& 3DGS
& \underline{18.63}/0.539/0.409
& 20.39/0.755/0.205
& 14.01/0.491/0.376
& 17.68/0.595/0.330 \\
& NeRF-W
& 13.82/0.233/0.631
& 10.71/0.222/0.687
& 10.81/0.411/0.758
& 11.78/0.289/0.692 \\
& Aleth-NeRF
& 11.45/0.154/0.772
& 11.34/0.245/0.758
& 9.87/0.249/0.791
& 10.89/0.216/0.774 \\
& GS-W
& 18.33/0.618/0.377
& 20.49/0.765/0.222
& 15.79/0.618/0.344
& 18.20/0.667/0.314 \\
& LITA-GS
& 15.24/0.489/0.523
& 19.58/0.691/0.291
& 15.58/0.579/0.360
& 16.80/0.586/0.391 \\
& Luminance-GS
& 16.56/0.600/0.374
& \underline{21.06}/\underline{0.795}/\underline{0.194}
& 15.43/0.615/0.316
& 17.68/0.670/0.295 \\
\midrule
\multirow{3}{*}[0.1ex]{\rotatebox[origin=c]{90}{\scriptsize\textbf{Matched}}}
& Luminance-GS$^\dagger$
& 18.57/\underline{0.638}/\underline{0.352}
& 19.33/0.762/0.244
& \underline{18.22}/\underline{0.725}/\underline{0.226}
& \underline{18.71}/\underline{0.708}/\underline{0.274} \\
& LITA-GS$^\dagger$
& 16.36/0.449/0.599
& 17.31/0.612/0.417
& 15.39/0.589/0.394
& 16.36/0.550/0.470 \\
& \textbf{RefSift-GS}
& \textbf{20.65}/\textbf{0.666}/\textbf{0.325}
& \textbf{23.50}/\textbf{0.815}/\textbf{0.177}
& \textbf{20.57}/\textbf{0.761}/\textbf{0.209}
& \textbf{21.57}/\textbf{0.747}/\textbf{0.237} \\
\bottomrule
\end{tabular}
\caption{Mip-NeRF360-varying (Severe). Entries give PSNR$\uparrow$/SSIM$\uparrow$/LPIPS$\downarrow$. Groups and symbols follow Table~\ref{tab:lom_main_new}.}
\label{tab:mip_context_new}
}

\subsection{PG-Trust: Per-Gaussian Reference Trust}
\label{sec:pgtrust}
RefGuard estimates reliability independently in each view, whereas the same Gaussian is projected repeatedly across cameras. PG-Trust uses this shared representation to accumulate cross-view evidence: Gaussians repeatedly supported by reliable reference regions should retain high trust, while those repeatedly associated with unreliable regions should be treated cautiously.

Each Gaussian $k$ has a learnable reference-trust logit $a_k$ and trust value $q_k=\sigma(a_k)\in[0,1]$. Let $\omega_{ik}(u)$ denote its alpha-compositing contribution to pixel $u$ in view $i$, and let $\alpha_i^{\mathrm{trust}}(u)=\sum_k\omega_{ik}(u)$ be the accumulated alpha of the trust rendering. Rendering the trust values with the same splatting operator gives
\begin{equation}
\label{eq:pg_trust_render}
    Q_i(u)
    =
    \frac{\sum_k \omega_{ik}(u) q_k}
    {\alpha_i^{\mathrm{trust}}(u)+\epsilon}.
\end{equation}
The rendered average in Eq.~\ref{eq:pg_trust_render} is used only where a visible Gaussian provides support. We define
\begin{equation}
\label{eq:pg_trust_visibility}
\begin{aligned}
    V_i(u)&=\mathbf{1}\!\left[\alpha_i^{\mathrm{trust}}(u)>\tau_{\alpha}\right],\\
    \widetilde{Q}_i(u)&=V_i(u)Q_i(u)+1-V_i(u).
\end{aligned}
\end{equation}
Thus, Eq.~\ref{eq:pg_trust_visibility} assigns a pixel with negligible accumulated alpha the neutral trust value $\widetilde{Q}_i(u)=1$, rather than interpreting it as unreliable. Such pixels are also excluded from seed supervision below.

PG-Trust is trained without ground-truth contamination masks. High- and low-reliability RefGuard pixels define its reliable and unreliable seed sets:
\begin{align}
\label{eq:pg_trust_seeds}
    S_i^{+}
    &=
    \{u \mid M_i^{\mathrm{RG}}(u) \ge \tau_{+}\},
    \nonumber\\
    S_i^{-}
    &=
    \{u \mid M_i^{\mathrm{RG}}(u) \le \tau_{-}\}.
\end{align}
Pixels in the sets defined by Eq.~\ref{eq:pg_trust_seeds} receive labels $y_i(u)=1$ and $y_i(u)=0$, respectively, while pixels between the thresholds do not supervise the trust field. The per-view trust loss is
\begin{equation}
\label{eq:pg_trust_loss}
\begin{aligned}
    \mathcal{L}_{\mathrm{PG}}
    &=
    \frac{1}{\mathcal{N}_i}
    \sum_{u\in S_i^{+}\cup S_i^{-}}
    w_i(u)\,
    \mathrm{BCE}\!\left(\widetilde{Q}_i(u),y_i(u)\right),\\
    \mathcal{N}_i
    &=
    \max\!\left\{\sum_{u\in S_i^{+}\cup S_i^{-}} w_i(u),1\right\}.
\end{aligned}
\end{equation}

\begin{table}[!t]
\lommaintable
\end{table}

More explicitly, the seed weights are
\begin{equation}
\label{eq:pg_seed_weight}
    w_i(u)=V_i(u)\left[w_{+}\mathbf{1}_{S_i^{+}}(u)
    +w_{-}H_i(u)\mathbf{1}_{S_i^{-}}(u)\right],
\end{equation}
where $w_{+}$ and $w_{-}$ are fixed seed-class weights and $H_i(u)\in[0,1]$ is the detached geometric confidence defined below. Equation~\ref{eq:pg_seed_weight} downweights unreliable seeds with weak geometric support. The trust update in Eq.~\ref{eq:pg_trust_loss} is skipped when the visible seed ratio $|\{u:V_i(u)\mathbf{1}_{S_i^{+}\cup S_i^{-}}(u)=1\}|/|\Omega_i|$ falls below $r_{\min}$. Gaussian geometry and opacity are detached in this auxiliary path, so $\mathcal{L}_{\mathrm{PG}}$ updates the trust logits without directly perturbing the scene representation.

PG-Trust refines rather than replaces RefGuard. We convert $\widetilde{Q}_i$ into an attenuation factor $F_i^{\mathrm{PG}}=m_{\mathrm{PG}}+(1-m_{\mathrm{PG}})\widetilde{Q}_i^{\nu}$ with $\nu=1$ in all experiments and a nonzero minimum $m_{\mathrm{PG}}$. Its applicability combines three conservative conditions. The reference-level factor $g_i^{\mathrm{mis}}$ increases as the mean RefGuard reliability decreases; $U_i(u)$ is high only within the soft interval $[\tau_{-},\tau_{+}]$; and the geometric factor $G_i(u)$ is derived from the detached enhanced-render alpha, with a nonzero floor that retains limited refinement under weak geometric support. The corresponding unfloored geometric confidence is denoted by $H_i(u)$ in Eq.~\ref{eq:pg_seed_weight}. We write the applicability and effective auxiliary weight as
\begin{equation}
\label{eq:pg_applicability}
\begin{aligned}
    A_i(u)&=b_{\mathrm{PG}}\,r(t)\,g_i^{\mathrm{mis}}\,U_i(u)\,G_i(u),\\
    \widetilde{\lambda}_{\mathrm{PG},i}
    &=\lambda_{\mathrm{PG}}g_i^{\mathrm{mis}},
\end{aligned}
\end{equation}
where $r(t)$ is the linear warm-up ramp and $b_{\mathrm{PG}}$ is the prior-blend weight. The final reliability is
\begin{equation}
\label{eq:final_reliability}
    M_i^{\mathrm{final}}(u)
    = M_i^{\mathrm{RG}}(u)
    \left[1-A_i(u)\left(1-F_i^{\mathrm{PG}}(u)\right)\right].
\end{equation}
The applicability in Eq.~\ref{eq:pg_applicability} increases only after PG-Trust warm-up, for globally suspicious references, within the uncertain RefGuard interval, and where accumulated alpha provides adequate support. These conditions prevent the representation-level prior from overriding high-confidence per-view evidence. Because $F_i^{\mathrm{PG}}\leq1$, Eq.~\ref{eq:final_reliability} can only attenuate RefGuard reliability, not restore rejected supervision. When the trust rendering has low alpha, $\widetilde{Q}_i=1$ and hence $F_i^{\mathrm{PG}}=1$, so PG-Trust leaves RefGuard unchanged. Standard 3DGS densification is otherwise unchanged: duplicated and split Gaussians inherit their parent trust logit, while pruned Gaussians discard it. PG-Trust therefore serves as a conditional, conservative refinement of RefGuard rather than an independent pollution detector.

\begin{table*}[!t]
\mipmaintable
\end{table*}

\subsection{Risk-Consistent Supervision}
Let $M_i=M_i^{\mathrm{final}}$ be detached when supervising the enhanced branch. This prevents the reconstruction objective from being reduced trivially by lowering the reliability weights. The reference-guided reconstruction terms remain differentiable with respect to $C_i^{\mathrm{enh}}$ and therefore update the shared Gaussian representation, including geometry and opacity. RefSift-GS mitigates unreliable geometric as well as appearance gradients by attenuating their reference weights; it does not freeze these parameters. We define $\mathcal{L}_{\mathrm{pix}}(C_i^{\mathrm{enh}},R_i;M_i)$ as the sum of $M_i(u)\lVert C_i^{\mathrm{enh}}(u)-R_i(u)\rVert_1$ normalized by $3\sum_u M_i(u)+\epsilon$. This is the direct soft relaxation of $\mathcal{R}_{\mathrm{clean}}$, while its normalization keeps the loss scale comparable as the reliable area changes.

Applying the same mask directly to SSIM would not remove unreliable pixels from its overlapping local windows. We therefore construct a stop-gradient replacement target:
\begin{equation}
\label{eq:replacement_target}
    T_i(u) =
    M_i(u) R_i(u)
    +
    \left(1-M_i(u)\right)
    \operatorname{sg}\!\left(C_i^{\mathrm{enh}}(u)\right),
\end{equation}
where $\operatorname{sg}(\cdot)$ denotes stop-gradient. In Eq.~\ref{eq:replacement_target}, reliable regions retain the reference target. As $M_i(u)$ decreases, the target approaches the current detached render, so suspect reference content contributes progressively less structural gradient without requiring a hard binary mask. The reference-guided enhanced component jointly optimizes the reliability-weighted $\ell_1$ term, SSIM, and PG-Trust BCE:

\begin{equation}
\label{eq:reference_objective}
\begin{aligned}
    \mathcal{L}_{\mathrm{ref}}
    ={}& \lambda_{\mathrm{enh}}
    \Big[(1-\lambda_{\mathrm{ssim}})\mathcal{L}_{\mathrm{pix}} \\
    &\quad + \lambda_{\mathrm{ssim}}
    \big[1-\mathrm{SSIM}(C_i^{\mathrm{enh}},T_i)\big]\Big] \\
    &{}+ \widetilde{\lambda}_{\mathrm{PG},i}\mathcal{L}_{\mathrm{PG}}.
\end{aligned}
\end{equation}
In Eq.~\ref{eq:reference_objective}, $\lambda_{\mathrm{enh}}=0.5$ weights the enhanced branch, and $\widetilde{\lambda}_{\mathrm{PG},i}$ is the effective PG-Trust auxiliary weight for view $i$. The remaining captured-light reconstruction and appearance regularization terms are unchanged. RefGuard supplies the primary local estimate, PG-Trust contributes a conditional representation-level prior, and target replacement suppresses structural gradients from suspect reference content. Together, these operations form a practical surrogate motivated by latent clean-reference risk rather than a claim of statistical consistency. Inference uses the original splatting renderer without $R_i$ or reliability computation; implementation and efficiency details are provided in Appendices~\suppref{sec:supp_new_implementation}{F} and~\suppref{sec:supp_new_efficiency}{G}.

\begin{figure*}[!t]
\centering
\setlength{\tabcolsep}{0.6pt}
\setlength{\fboxsep}{0pt}
\setlength{\fboxrule}{0.6pt}
\renewcommand{\arraystretch}{0.92}
\scriptsize
\newcommand{\qualWidth}{0.106\textwidth}
\newcommand{\buuFull}[1]{%
\begin{overpic}[width=\qualWidth]{#1}%
\put(18,7){\color{yellow!70!red}\linethickness{0.7pt}\framebox(44,22){}}%
\end{overpic}}
\newcommand{\shrubFull}[1]{%
\begin{overpic}[width=\qualWidth]{#1}%
\put(14,44){\color{yellow!70!red}\linethickness{0.7pt}\framebox(44,22){}}%
\end{overpic}}
\newcommand{\zoomCrop}[2]{%
\fcolorbox{yellow!70!red}{white}{%
\includegraphics[width=\dimexpr\qualWidth-2\fboxrule\relax,#2]{#1}}}
\begin{tabular}{@{}ccccccccc@{}}
\buuFull{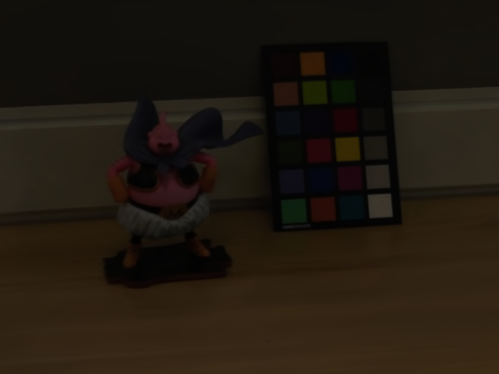} &
\buuFull{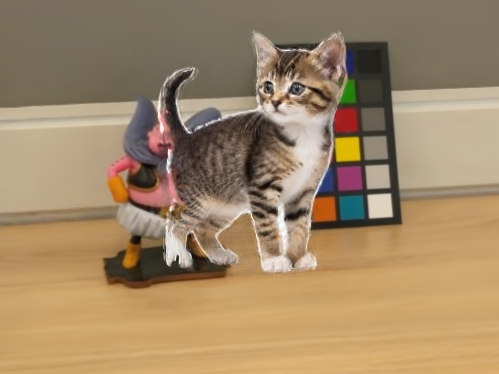} &
\buuFull{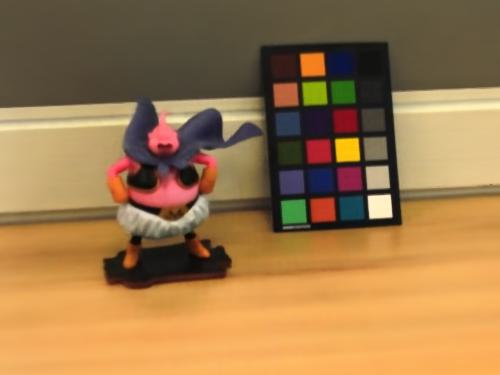} &
\buuFull{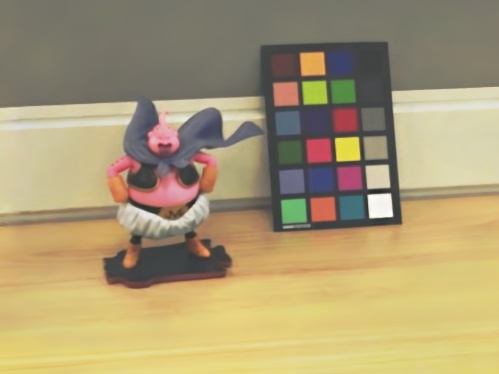} &
\buuFull{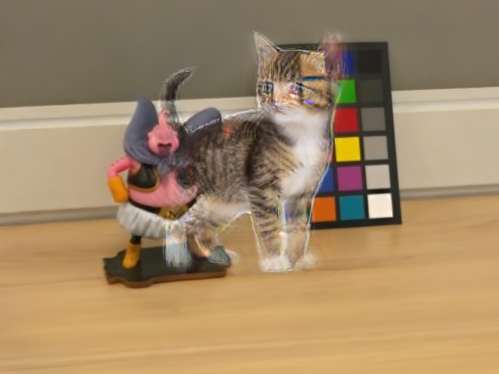} &
\buuFull{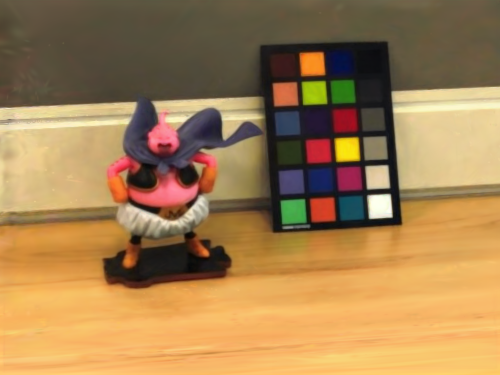} &
\buuFull{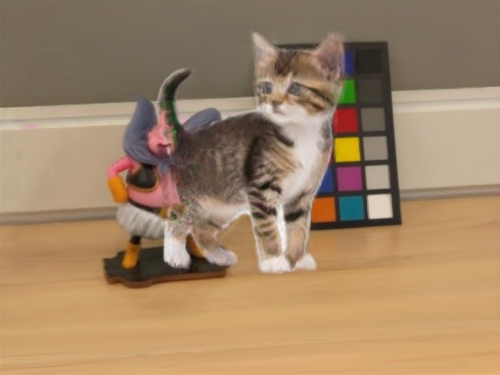} &
\buuFull{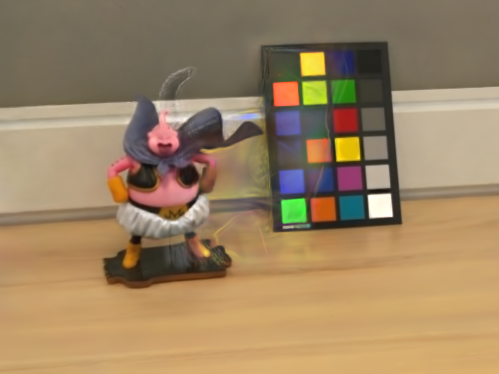} &
\buuFull{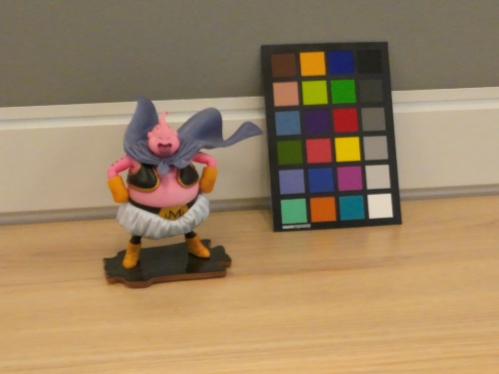} \\[-2pt]
\zoomCrop{figures/LOM/low_buu_3dgs.png}{trim=90 34 189 230,clip} &
\zoomCrop{figures/LOM/low_buu_3dgs_dagger.png}{trim=90 34 189 230,clip} &
\zoomCrop{figures/LOM/low_buu_aleth_nerf.jpg}{trim=90 34 189 230,clip} &
\zoomCrop{figures/LOM/low_buu_luminance_gs.png}{trim=90 34 189 230,clip} &
\zoomCrop{figures/LOM/low_buu_luminance_gs_dagger.png}{trim=90 34 189 230,clip} &
\zoomCrop{figures/LOM/low_buu_lita_gs.png}{trim=90 34 189 230,clip} &
\zoomCrop{figures/LOM/low_buu_lita_gs_dagger.png}{trim=90 34 189 230,clip} &
\zoomCrop{figures/LOM/low_buu_refsift_gs.png}{trim=90 34 189 230,clip} &
\zoomCrop{figures/LOM/low_buu_gt.png}{trim=90 34 189 230,clip} \\
3DGS & 3DGS$^\dagger$ & Aleth-NeRF & Luminance-GS & Luminance-GS$^\dagger$
& LITA-GS & LITA-GS$^\dagger$ & \textbf{RefSift-GS} & GT \\
\addlinespace[2pt]
\shrubFull{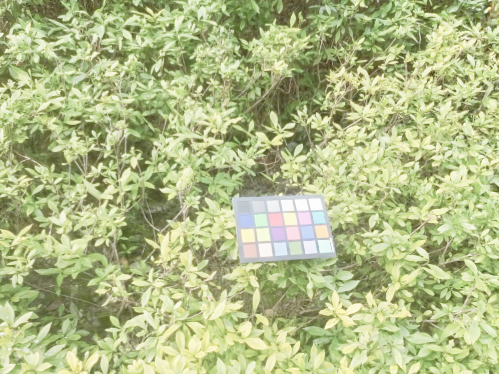} &
\shrubFull{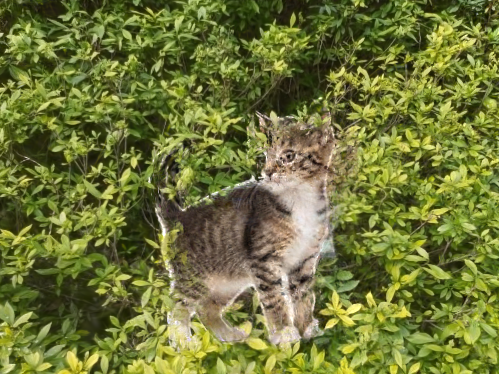} &
\shrubFull{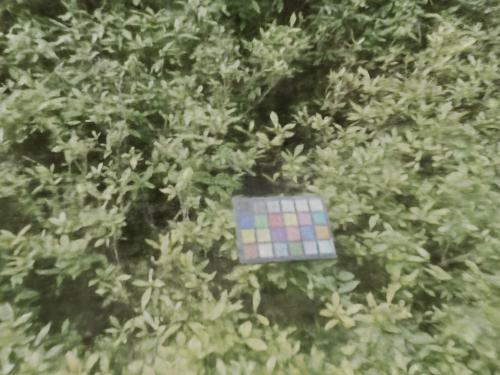} &
\shrubFull{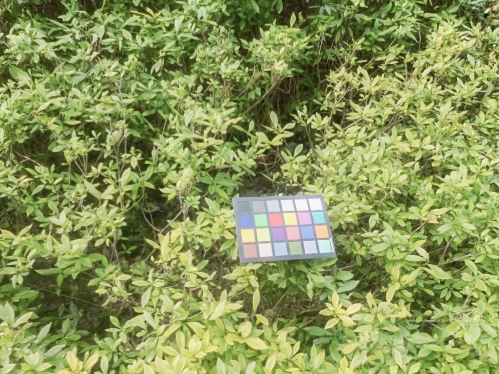} &
\shrubFull{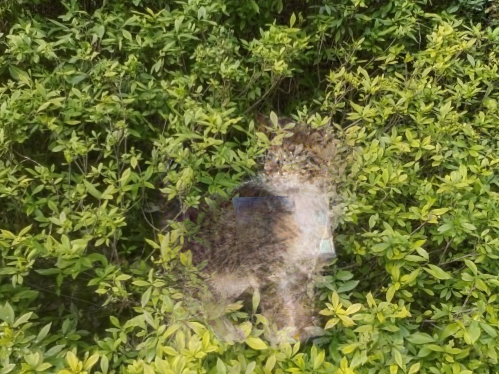} &
\shrubFull{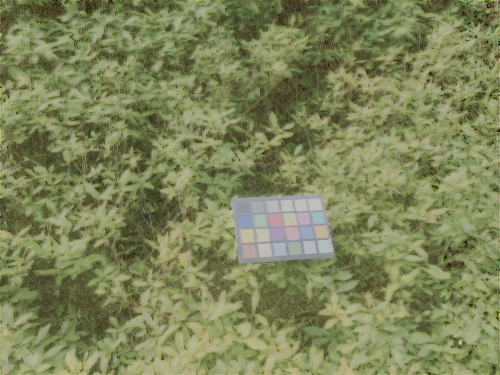} &
\shrubFull{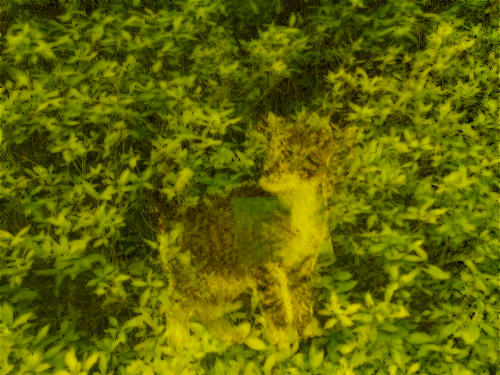} &
\shrubFull{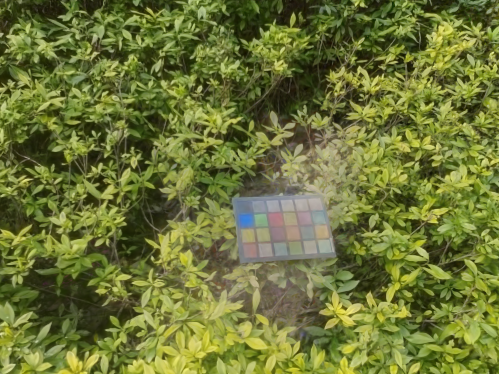} &
\shrubFull{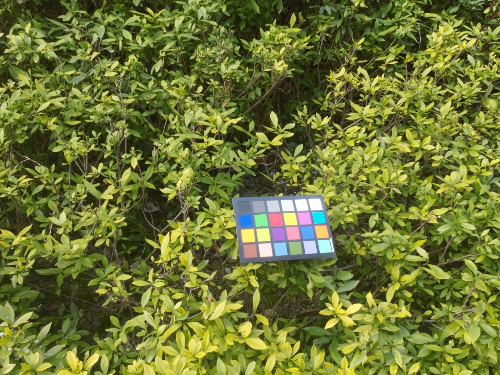} \\[-2pt]
\zoomCrop{figures/LOM/over_shrub_3dgs.png}{trim=70 219 209 45,clip} &
\zoomCrop{figures/LOM/over_shrub_3dgs_dagger.png}{trim=70 219 209 45,clip} &
\zoomCrop{figures/LOM/over_shrub_aleth_nerf.jpg}{trim=70 219 209 45,clip} &
\zoomCrop{figures/LOM/over_shrub_luminance_gs.png}{trim=70 219 209 45,clip} &
\zoomCrop{figures/LOM/over_shrub_luminance_gs_dagger.png}{trim=70 219 209 45,clip} &
\zoomCrop{figures/LOM/over_shrub_lita_gs.png}{trim=70 219 209 45,clip} &
\zoomCrop{figures/LOM/over_shrub_lita_gs_dagger.png}{trim=70 219 209 45,clip} &
\zoomCrop{figures/LOM/over_shrub_refsift_gs.png}{trim=70 219 209 45,clip} &
\zoomCrop{figures/LOM/over_shrub_gt.png}{trim=70 219 209 45,clip} \\
3DGS & 3DGS$^\dagger$ & Aleth-NeRF & Luminance-GS & Luminance-GS$^\dagger$
& LITA-GS & LITA-GS$^\dagger$ & \textbf{RefSift-GS} & GT
\end{tabular}
\caption{Novel-view synthesis comparison on representative LOM views. Top and
bottom groups show low-light \textit{buu} and overexposed \textit{shrub},
respectively. $\dagger$ denotes direct retraining with the same Mild
contaminated references without reliability sifting. Yellow boxes indicate
identical crops shown below each full view.}
\label{fig:lom_benchmark_qualitative_new}
\end{figure*}

\section{Experiments}

\newcommand{\componentablationtable}{%
\begin{table}[!t]
\centering
\scriptsize
\setlength{\tabcolsep}{2.6pt}
\renewcommand{\arraystretch}{0.98}
\resizebox{\columnwidth}{!}{%
\begin{tabular}{lcccc}
\toprule
Setting & PSNR$\uparrow$ & SSIM$\uparrow$ & LPIPS$\downarrow$ & $\Delta$ PSNR \\
\midrule
\multicolumn{5}{@{}l}{\textit{Stage I: RefGuard} (base: dense supervision)} \\
\addlinespace[1pt]
Dense reference supervision & 18.63 & 0.775 & 0.308 & 0.00 \\
Residual only & 20.95 & 0.812 & 0.285 & +2.32 \\
DINO only & 19.33 & 0.790 & 0.291 & +0.70 \\
Residual $+$ DINO & 21.61 & 0.832 & 0.258 & +2.98 \\
Full RefGuard & \textbf{22.11} & \textbf{0.835} & \textbf{0.250}
& \textbf{+3.48} \\
\midrule
\multicolumn{5}{@{}l}{\textit{Stage II: PG-Trust} (base: Full RefGuard)} \\
\addlinespace[1pt]
Full RefGuard & 22.11 & 0.835 & \textbf{0.250} & 0.00 \\
$+$ 2D smoothing control & 21.57 & 0.825 & 0.270 & -0.54 \\
$+$ Per-Gaussian EMA aggregation & 21.42 & 0.829 & 0.263 & -0.69 \\
$+$ PG-Trust w/o uncertainty restriction & 21.58 & 0.831 & 0.266 & -0.53 \\
$+$ Full PG-Trust (RefSift-GS) & \textbf{22.60} & \textbf{0.843}
& 0.251 & \textbf{+0.49} \\
\bottomrule
\end{tabular}}
\caption{Five-scene component ablation on LOM low-light under
Moderate contamination. Stage II builds on Full RefGuard.}
\label{tab:component_ablation_new}
\end{table}
}

\subsection{Experimental Setup}

We evaluate on LOM~\citep{cui2024alethnerf}, which contains five scenes under low light and overexposure, and Mip-NeRF360-varying, which is derived from Mip-NeRF360~\citep{barron2022mipnerf360} with synthetic exposure changes applied to its training views~\citep{cui2025luminancegs}. We report PSNR, SSIM~\citep{wang2004ssim}, and LPIPS~\citep{zhang2018lpips} against uncontaminated held-out targets: normally exposed LOM views and the original Mip-NeRF360 test views. Native-supervision baselines retain their original inputs, whereas input-matched variants receive the same contaminated, normally exposed references as RefSift-GS.

LOM input-matched variants share the same data split and $10{,}000$-iteration budget; RefSift-GS trains for $7{,}000$ iterations on Mip-NeRF360-varying. Baseline adaptations and schedules are in Appendix Tables~\suppref{tab:supp_new_matched_protocol}{C.1} and~\suppref{tab:supp_new_pg_config}{F.2}. Unless otherwise stated, LOM comparisons use Mild contamination, whereas the matched Mip-NeRF360-varying comparison uses Severe contamination. Mild, Moderate, and Severe denote nominal image-space occlusion settings of $25\%$, $35\%$, and $45\%$, respectively. The main protocol uses 3D-anchored contaminants; suitcase locations vary independently across views. Contamination masks are never used for training. Appendix Fig.~\suppref{fig:supp_new_contamination_grid}{A.1} shows the construction.

\begin{figure}[!t]
\centering
\includegraphics[width=\columnwidth]{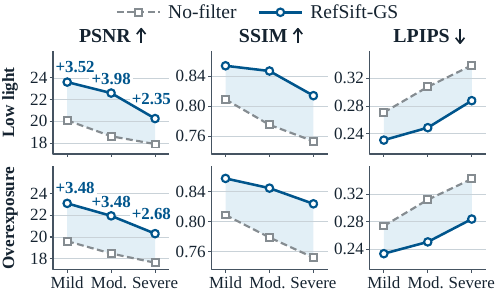}
\caption{Five-scene LOM means under increasing 3D-anchored contamination. Blue labels give PSNR gains over dense supervision in dB.}
\label{fig:lom_controlled_new}
\end{figure}

\componentablationtable

\subsection{Main Results}

On LOM, RefSift-GS exceeds Luminance-GS$^\dagger$ by $3.52$ dB under low light and $3.48$ dB under overexposure with identical references (Table~\ref{tab:lom_main_new}). Dense supervision reproduces reference-only content in held-out renderings, while sifting suppresses these artifacts and preserves nearby detail (Fig.~\ref{fig:lom_benchmark_qualitative_new}). The comparison isolates the effect of filtering because the two methods share their reconstruction pipeline and receive the same low-light observations and references. Appendix Tables~\suppref{tab:supp_new_lom_low}{B.1} and~\suppref{tab:supp_new_lom_over}{B.2} give per-scene results. For the same selected runs, mean PSNR changes from $23.62/23.10$ dB at the selected checkpoints to $22.52/21.27$ dB at fixed 10k.

On Mip-NeRF360-varying with Severe contamination, RefSift-GS gains $2.86$ dB over Luminance-GS$^\dagger$ (Table~\ref{tab:mip_context_new}) and improves all three means over residual trimming (Appendix Table~\suppref{tab:supp_residual_trimming}{H.1}). Appendix Fig.~\suppref{fig:supp_new_mip_qualitative}{C.1} shows aligned views, and Appendix Table~\suppref{tab:supp_mip_seven}{C.2} extends the comparison to seven scenes.

On LOM low-light/Mild, reference-based exposure and color correction followed by 3DGS gives $20.28$ dB versus our $23.62$ across five scenes. On \textit{buu}/Mild, adapting the WildGaussians mask~\citep{kulhanek2024wildgaussians} to reference supervision gives $23.24$ dB versus our $25.74$ (Appendix Table~\suppref{tab:supp_reference_controls}{H.2}).

\subsection{Real-World Evaluation on RealRef-15}
\begin{table}[!t]
\centering\small
\begin{tabular*}{\columnwidth}{@{\extracolsep{\fill}}lrrr@{}}
\toprule
Method & PSNR$\uparrow$ & SSIM$\uparrow$ & LPIPS$\downarrow$ \\
\midrule
Luminance-GS & \realLum{\meanNext} \\
LITA-GS & \realLita{\meanCols} \\
\midrule
Luminance-GS$^\dagger$ & \realLumDense{\meanCols} \\
LITA-GS$^\dagger$ & \realLitaDense{\meanCols} \\
\textbf{RefSift-GS} & \realOurs{\meanBest} \\
\bottomrule
\end{tabular*}
\caption{Equal-weight means on RealRef-15 (\realSceneCount{} handheld captures, \realTestCount{} test views). All methods use low light. The lower three share occluded references at their own poses.}
\label{tab:real_handheld}
\end{table}
We evaluate \realTestCount{} independent test views at 10k steps (seed 42). RefSift-GS gains \realLumDenseGain/\realLitaDenseGain{} dB over dense-reference Luminance-GS/LITA-GS and \realLumNativeGain/\realLitaNativeGain{} dB over their native counterparts (Table~\ref{tab:real_handheld}). It beats both dense-reference baselines in PSNR on all \realSceneCount{} captures and ranks first overall on \realPsnrWins{} of \realSceneCount{}. Appendix~\suppref{sec:supp_real_capture}{J} gives per-scene scores, four visual comparisons and the 2k low-light warm-up protocol.

\subsection{Robustness to Reference Contamination}

RefSift-GS improves PSNR over dense supervision in all six LOM severity and illumination settings, by $3.25$ dB on average (Fig.~\ref{fig:lom_controlled_new}). When suitcase positions vary independently across views, the gains are $+1.63$ dB at $30\%$ coverage and $+1.04$ dB at $10\%$. The varying positions prevent a suitcase from supplying consistent evidence across views. The smaller gain at low coverage measures the effect of filtering when most reference pixels already agree with the scene. Appendix~\suppref{sec:supp_new_suitcase}{D} gives the per-scene scores and means (Tables~\suppref{tab:supp_new_suitcase}{D.1} and~\suppref{tab:transient_objects}{D.2}).

\subsection{Ablation and Reliability Analysis}

\paragraph{Component contributions.}
Combining residual and DINO evidence gains $2.98$ dB over dense supervision, rising to $3.48$ dB with reference-level calibration (Table~\ref{tab:component_ablation_new}). The photometric cue detects local mismatch, and the semantic cue tolerates illumination differences. 2D smoothing, Gaussian EMA and unrestricted PG-Trust all underperform Full RefGuard. Restricting PG-Trust to uncertain regions adds $0.49$ dB ($0.49\pm0.02$ dB across three seeds at fixed 10k). Its effect ranges from $-0.80$ dB on \textit{sofa} to $+2.31$ dB on \textit{chair} (Appendix Tables~\suppref{tab:supp_new_pgtrust_scene}{E.3} and~\suppref{tab:pgtrust_seed_stability}{E.5}).

\paragraph{Reliability estimation quality.}
Against offline masks, RefGuard reaches $0.886$ AUPRC versus $0.811/0.782$ for residual/DINO alone. PG-Trust changes global rankings little but raises AUPRC from $0.216$ to $0.225$ on the harder PG-applicable pixels ($20.7\%$ of evaluated pixels). During training, it attenuates weights by more than $1\%$ on $20.64\%$ of sampled pixels. RefGuard AUPRC rises from $0.917$ at 1k to $0.936$ at 10k. These measures describe different effects. AUPRC ranks pixels against an offline mask, while the attenuation fraction measures the change to the training loss weights. Appendix~\suppref{sec:supp_new_reliability}{E} reports per-scene and aggregate reliability (Tables~\suppref{tab:supp_new_reliability}{E.1} and~\suppref{tab:reliability_quality}{E.2}).

\paragraph{Clean-reference retention and oracle gap.}
Averaged over the five LOM low-light scenes, RefSift-GS remains within $0.10$ dB of dense supervision when the references are clean, indicating that reliability sifting does not materially suppress valid supervision in this setting. This retention is consistent with the design of reference-level calibration, which keeps globally compatible references active. Under Moderate contamination, its $22.60$ dB result is only $0.54$ dB below offline oracle-mask supervision, suggesting that learned reliability captures much of the benefit of identifying mismatched pixels. Appendix Table~\suppref{tab:supp_new_clean_oracle}{E.4} reports complete metrics for both diagnostic settings.

\FloatBarrier
\section{Conclusion}
We present RefSift-GS for novel-view synthesis from challenging-light observations and normally exposed references that may differ in content. RefGuard estimates pixel-level reliability from photometric and semantic evidence. PG-Trust refines uncertain regions using persistent per-Gaussian trust. The resulting supervision preserves valid reference gradients and attenuates gradients from mismatched content. RefSift-GS improves on input-matched dense supervision under controlled contamination on LOM and Mip-NeRF360-varying and with physical occluders on RealRef-15. With clean references on LOM low-light, performance stays close to dense supervision.

\bibliography{references}

\ifdefined\RefSiftWithAppendix
  \clearpage
  \appendix
\raggedbottom
\setcounter{secnumdepth}{1}
\numberwithin{figure}{section}
\numberwithin{table}{section}
\numberwithin{equation}{section}
\setcounter{figure}{0}
\setcounter{table}{0}

\newcommand{\appendixContaminationPanel}[1]{%
  \section{Controlled Reference-Contamination Construction}
  \label{sec:supp_new_contamination}

  \noindent\begin{minipage}{\textwidth}
  \centering
  \includegraphics[width=#1\textwidth]{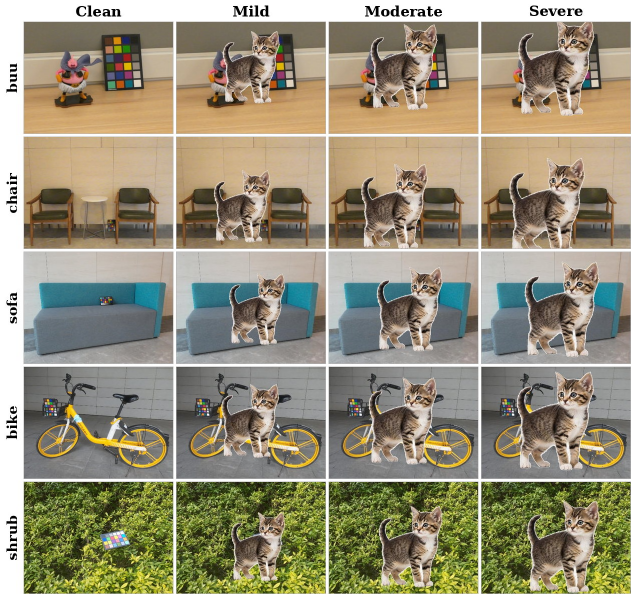}
  \captionof{figure}{Controlled reference contamination on LOM. Each row shows one scene at a fixed pose, from a clean reference to Mild, Moderate and Severe contamination.}
  \label{fig:supp_new_contamination_grid}
  \end{minipage}\par
}

\ifdefined\RefSiftWithAppendix
  \twocolumn[{%
    {\centering
    {\Large\bfseries Appendix\par}
    \smallskip
    {\normalsize\itshape RefSift-GS: Reference Sifting in 3D Gaussian Splatting for Novel View Synthesis Under Challenging Illumination\par}
    \medskip\hrule height 0.4pt\medskip}%
    \appendixContaminationPanel{0.80}%
  }]
\else
  \AddToHookNext{cmd/@maketitle/after}{\appendixContaminationPanel{0.42}}
  \maketitle
\fi

Starting from a clean, normally exposed reference, we place an RGBA foreground
card at a common 3D location and render it camera-facing into each reference
view. Its position and scale follow the camera projection, creating persistent
cross-view content mismatch while preserving useful supervision elsewhere. The
synthetic masks are not provided to the model, and both illumination settings
use the same construction. Mild, Moderate, and Severe denote nominal image-space
occlusion settings of $25\%$, $35\%$, and $45\%$, respectively.
Figure~\ref{fig:supp_new_contamination_grid} shows
all five LOM scenes; each row uses one camera view to compare the clean
reference with three contamination levels.
For each training pose on LOM and Mip-NeRF360-varying, we use the corresponding
original, normally exposed reference. The foreground card depicts a cat.
For a reference of height $H$ and width $W$, we measure coverage as
$\lvert\{u:\alpha_{\rm card}(u)>0.05\}\rvert/(HW)$.
All held-out targets are clean. We use no separate split for unseen occluder
categories or locations. Appendix~\ref{sec:supp_new_suitcase} describes the
independently placed suitcases.

\section{Full Per-Scene Results on LOM}
\label{sec:supp_new_lom_per_scene}

Tables~\ref{tab:supp_new_lom_low} and~\ref{tab:supp_new_lom_over} provide the
per-scene values corresponding to the methods in Table~1 of the main paper.
Each populated entry reports PSNR, SSIM, and LPIPS in that order.
For the RefSift-GS low-light row, the selected seeds for \textit{buu},
\textit{chair}, \textit{sofa}, \textit{bike}, and \textit{shrub} were 42,
45, 43, 47, and 45, respectively. The corresponding checkpoints were at
5k, 5k, 10k, 7k, and 5k iterations. Under overexposure, all five selected
checkpoints were at 5k. Table~\ref{tab:supp_residual_trimming} evaluates
these same runs at 10k.

\begin{table*}[!t]
\centering
\small
\setlength{\tabcolsep}{1.4pt}
\begin{tabular}{@{}lcccccc@{}}
\toprule
Method & \textit{buu} & \textit{chair} & \textit{sofa} & \textit{bike} & \textit{shrub} & Mean \\
\midrule
3DGS & 7.53/0.299/0.442 & 6.06/0.151/0.742 & 6.31/0.216/0.723 & 6.37/0.077/0.781 & 8.15/0.044/0.620 & 6.88/0.157/0.662 \\
Aleth-NeRF & 20.22/0.859/0.315 & 20.93/0.818/0.468 & 19.52/0.857/0.354 & 20.46/0.727/0.499 & 18.24/0.511/0.448 & 19.87/0.754/0.417 \\
Luminance-GS & \underline{21.24}/\underline{0.910}/0.181 & 17.38/0.835/0.340 & \underline{24.14}/\underline{0.908}/\textbf{0.260} & 16.64/0.751/0.390 & 11.61/0.608/0.276 & 18.20/0.802/0.289 \\
LITA-GS & 20.51/0.879/\underline{0.179} & \underline{22.00}/\underline{0.844}/0.292 & 19.14/0.868/0.271 & \textbf{22.00}/0.782/0.315 & 18.55/0.624/0.272 & \underline{20.44}/0.799/\underline{0.266} \\
\midrule
3DGS$^\dagger$ & 17.38/0.798/0.266 & 18.90/0.781/0.320 & 18.06/0.791/0.364 & 18.74/0.757/\underline{0.306} & 17.23/0.739/0.172 & 18.06/0.773/0.286 \\
Luminance-GS$^\dagger$ & 19.25/0.846/0.237 & 21.04/0.816/\underline{0.284} & 20.19/0.824/0.369 & \underline{21.16}/\underline{0.784}/\textbf{0.299} & \underline{18.85}/\textbf{0.777}/\textbf{0.167} & 20.10/\underline{0.809}/0.271 \\
LITA-GS$^\dagger$ & 17.91/0.815/0.272 & 20.00/0.789/0.323 & 20.05/0.809/0.350 & 18.41/0.706/0.414 & 16.02/0.490/0.354 & 18.48/0.722/0.343 \\
RefSift-GS & \textbf{25.74}/\textbf{0.919}/\textbf{0.164} & \textbf{25.03}/\textbf{0.877}/\textbf{0.237} & \textbf{26.95}/\textbf{0.915}/\underline{0.269} & 20.81/\textbf{0.785}/0.316 & \textbf{19.57}/\underline{0.775}/\underline{0.169} & \textbf{23.62}/\textbf{0.854}/\textbf{0.231} \\
\bottomrule
\end{tabular}
\caption{Detailed quantitative comparison on the LOM low-light subset. All
methods in the lower block receive the same Mild contaminated references.
The symbol $\dagger$ denotes direct retraining with these references without
    reliability sifting. Cells report PSNR/SSIM/LPIPS. Bold and underlined values denote the best and
    second-best results, respectively.}
\label{tab:supp_new_lom_low}
\end{table*}

\begin{table*}[!t]
\centering
\small
\setlength{\tabcolsep}{1.4pt}
\begin{tabular}{@{}lcccccc@{}}
\toprule
Method & \textit{buu} & \textit{chair} & \textit{sofa} & \textit{bike} & \textit{shrub} & Mean \\
\midrule
3DGS & 6.96/0.674/0.609 & 11.14/0.790/0.362 & 10.17/0.790/0.369 & 9.58/0.730/0.323 & 10.34/0.646/0.299 & 9.64/0.726/0.392 \\
Aleth-NeRF & 16.78/0.805/0.611 & 20.08/0.820/0.499 & 17.85/0.852/0.458 & 19.85/0.773/0.392 & 15.91/0.477/0.483 & 18.09/0.745/0.488 \\
Luminance-GS & 17.45/\underline{0.856}/0.296 & \underline{21.95}/\underline{0.850}/\textbf{0.216} & \underline{20.78}/0.870/\textbf{0.216} & \textbf{24.77}/\textbf{0.859}/\textbf{0.178} & 16.09/0.791/0.159 & \underline{20.21}/\underline{0.845}/\textbf{0.213} \\
LITA-GS & 16.97/0.817/0.430 & 20.69/0.849/0.263 & 18.44/\underline{0.873}/0.306 & 20.17/0.770/0.304 & 15.85/0.428/0.416 & 18.42/0.747/0.344 \\
\midrule
3DGS$^\dagger$ & 17.38/0.798/\underline{0.266} & 18.90/0.781/0.320 & 18.06/0.791/0.364 & 18.74/0.757/0.306 & 17.23/0.739/0.172 & 18.06/0.773/0.286 \\
Luminance-GS$^\dagger$ & \underline{18.64}/0.823/0.277 & 20.75/0.814/0.298 & 19.47/0.819/0.350 & 20.12/0.783/\underline{0.303} & \underline{19.13}/\underline{0.807}/\underline{0.143} & 19.62/0.809/0.274 \\
LITA-GS$^\dagger$ & 18.26/0.817/0.271 & 20.27/0.793/0.290 & 19.98/0.809/0.347 & 19.07/0.739/0.321 & 14.68/0.333/0.418 & 18.45/0.698/0.329 \\
RefSift-GS & \textbf{22.49}/\textbf{0.880}/\textbf{0.219} & \textbf{25.70}/\textbf{0.883}/\underline{0.258} & \textbf{24.65}/\textbf{0.898}/\underline{0.279} & \underline{20.19}/\underline{0.785}/0.308 & \textbf{22.48}/\textbf{0.842}/\textbf{0.106} & \textbf{23.10}/\textbf{0.858}/\underline{0.234} \\
\bottomrule
\end{tabular}
\caption{Detailed quantitative comparison on the overexposed LOM views.
All methods in the lower block receive the same Mild contaminated references.
The symbol $\dagger$ denotes direct retraining with these references without
    reliability sifting. Cells report PSNR/SSIM/LPIPS. Bold and underlined values denote the best and
    second-best results, respectively.}
\label{tab:supp_new_lom_over}
\end{table*}

\FloatBarrier
\section{Matched-Baseline Adaptation Protocol}
\label{sec:supp_new_matched_protocol}

For the input-matched comparisons, the original challenging-illumination
images and each baseline's native optimization settings are retained. The only
change is how the same contaminated, normally exposed references enter the
training objective. Table~\ref{tab:supp_new_matched_protocol} summarizes these
adaptations. No contamination-specific hyperparameter search is performed.

\par\medskip\noindent\begin{minipage}{\columnwidth}
\centering
\small
\setlength{\tabcolsep}{2.4pt}
\begin{tabular*}{\columnwidth}{@{\extracolsep{\fill}}llccc@{}}
\toprule
Method & Target & Loss & Start & End \\
\midrule
3DGS$^\dagger$ & Image & $P$ & 1 & 10k \\
Luminance-GS$^\dagger$ & Enhanced & $0.5P$ & 1k & 10k / 7k \\
LITA-GS$^\dagger$ & Pseudo-target & $\mathcal L_1$ & 1 & 10k \\
\bottomrule
\end{tabular*}
\captionof{table}{Matched baseline adaptations. $P=0.8\mathcal L_1+0.2\mathcal L_{\mathrm{SSIM}}$. Endpoints for Luminance-GS are 10k on LOM and 7k on Mip-NeRF360-varying.}
\label{tab:supp_new_matched_protocol}
\end{minipage}\par\medskip

For 3DGS$^\dagger$, the contaminated reference directly replaces the image
target because 3DGS has no separate enhanced output. For
Luminance-GS$^\dagger$ and LITA-GS$^\dagger$, it supervises the enhanced
output while the original challenging-illumination branch and auxiliary
objectives are retained. The native optimizer, learning rates, densification
schedule, and loss weights are unchanged for each baseline.

\subsection{Qualitative Comparison on Mip-NeRF360-varying}

Figure~\ref{fig:supp_new_mip_qualitative} compares native methods, their
direct reference-supervised variants, and RefSift-GS. Direct reference
supervision can retain reference-only content and produce cross-view artifacts,
whereas RefSift-GS more closely preserves the normally exposed target
appearance.

\subsection{Seven-Scene Evaluation on Mip-NeRF360-varying}

Table~\ref{tab:supp_mip_seven} compares dense Luminance-GS supervision
with RefSift-GS on the seven scenes used by Luminance-GS. Both methods use
the same Severe references, seed 42, and a fixed 7k checkpoint. Across
\textit{bonsai}, \textit{kitchen}, \textit{room}, and \textit{stump}, the
mean PSNR gain is $2.65$ dB. Across all seven scenes, the reported mean PSNRs are $21.57$ and $18.82$ dB, a difference of $2.75$ dB at the reported precision. The largest gain is on \textit{kitchen}.
On \textit{room}, PSNR falls by $0.12$ dB while SSIM and LPIPS improve
slightly.

\par\medskip\noindent\begin{minipage}{\columnwidth}
\centering
\small
\begin{tabular*}{\columnwidth}{@{\extracolsep{\fill}}lcc@{}}
\toprule
Scene & Luminance-GS$^\dagger$ & RefSift-GS \\
\midrule
\textit{bicycle}  & 18.57 / 0.638 / 0.352 & 20.65 / 0.666 / 0.325 \\
\textit{garden}   & 19.33 / 0.762 / 0.244 & 23.50 / 0.815 / 0.177 \\
\textit{counter}  & 18.22 / 0.725 / 0.226 & 20.57 / 0.761 / 0.209 \\
\textit{bonsai}   & 16.23 / 0.688 / 0.299 & 19.56 / 0.738 / 0.255 \\
\textit{kitchen}  & 19.94 / 0.815 / 0.241 & 25.93 / 0.881 / 0.099 \\
\textit{room}     & 21.74 / 0.829 / 0.191 & 21.62 / 0.830 / 0.188 \\
\textit{stump}    & 17.73 / 0.583 / 0.383 & 19.13 / 0.600 / 0.372 \\
\midrule
Mean (7) & 18.82 / 0.720 / 0.267 & 21.57 / 0.756 / 0.232 \\
\bottomrule
\end{tabular*}
\captionof{table}{PSNR (dB), SSIM, and LPIPS on Mip-NeRF360-varying with Severe
reference contamination at 7k iterations. Each scene contributes equally
to the mean.}
\label{tab:supp_mip_seven}
\end{minipage}\par\medskip

\FloatBarrier
\twocolumn[{\begin{minipage}{\textwidth}
\centering
\includegraphics[width=0.93\textwidth]{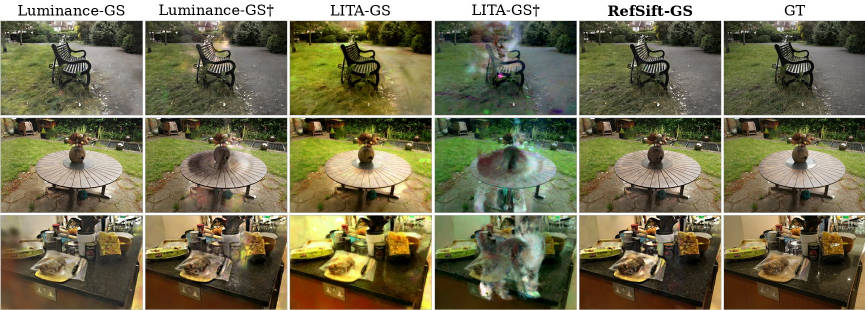}
\captionof{figure}{Qualitative comparison on Mip-NeRF360-varying using aligned held-out
views. Native Luminance-GS and LITA-GS use their original supervision.
$\dagger$ denotes direct retraining with the same Severe contaminated
references without reliability sifting, whereas RefSift-GS sifts these
references. Rows show \textit{bicycle}, \textit{garden}, and \textit{counter}.}
\label{fig:supp_new_mip_qualitative}
\par\medskip
\end{minipage}
\section{View-Specific Contamination}
\label{sec:supp_new_suitcase}

\begin{minipage}{\textwidth}
\centering
\includegraphics[width=0.93\textwidth]{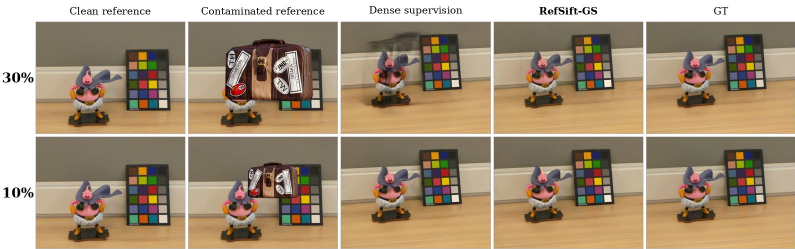}
\captionof{figure}{In about half of the normally exposed references, suitcase positions are sampled independently per view. Mean alpha-mask coverage is about $30\%$ or $10\%$ in affected views. Both methods use the same references. Masks are used only to construct the data. The first two columns show a \textit{buu} reference before and after contamination. The others share one held-out view per row.}
\label{fig:supp_new_suitcase}
\end{minipage}
}]

\par\medskip\noindent\begin{minipage}{\columnwidth}
\centering
\small
\setlength{\tabcolsep}{1.8pt}
\begin{tabular*}{\columnwidth}{@{\extracolsep{\fill}}lcc@{}}
\toprule
Scene & Dense & RefSift-GS \\
\midrule\multicolumn{3}{@{}l}{\textit{30\% coverage}} \\
\textit{buu} & 29.78/0.949/0.114 & \textbf{33.01}/\textbf{0.960}/\textbf{0.096} \\
\textit{chair} & 27.01/0.889/0.196 & \textbf{31.67}/\textbf{0.929}/\textbf{0.152} \\
\textit{sofa} & 32.04/0.934/0.180 & \textbf{32.69}/\textbf{0.938}/0.186 \\
\textit{bike} & 25.40/0.875/0.200 & 25.15/0.873/\textbf{0.190} \\
\textit{shrub} & 21.76/0.824/0.124 & 21.62/\textbf{0.825}/0.124 \\
Mean & 27.20/0.894/0.163 & \textbf{28.83}/\textbf{0.905}/\textbf{0.150} \\
\midrule\multicolumn{3}{@{}l}{\textit{10\% coverage}} \\
\textit{buu} & 32.74/0.961/0.098 & \textbf{33.74}/\textbf{0.962}/\textbf{0.093} \\
\textit{chair} & 30.20/0.922/0.170 & \textbf{30.73}/\textbf{0.927}/\textbf{0.159} \\
\textit{sofa} & 29.67/0.927/0.233 & \textbf{32.28}/\textbf{0.938}/\textbf{0.182} \\
\textit{bike} & 25.81/0.865/0.264 & \textbf{26.65}/\textbf{0.876}/\textbf{0.192} \\
\textit{shrub} & 21.94/0.823/0.127 & \textbf{22.16}/\textbf{0.833}/\textbf{0.114} \\
Mean & 28.07/0.899/0.178 & \textbf{29.11}/\textbf{0.907}/\textbf{0.148} \\
\bottomrule
\end{tabular*}
\captionof{table}{Per-scene results under view-specific suitcase contamination
on LOM low-light (PSNR/SSIM/LPIPS). Coverage is measured within contaminated reference views.}
\label{tab:supp_new_suitcase}
\end{minipage}\par\medskip

\par\medskip\noindent\begin{minipage}{\columnwidth}
\centering
\small
\setlength{\tabcolsep}{2.2pt}
\begin{tabular}{@{}llrrr@{}}
\toprule
Coverage & Method & PSNR$\uparrow$ & SSIM$\uparrow$ & LPIPS$\downarrow$ \\
\midrule
\multirow{2}{*}{$30\%$}
& Dense & 27.20 & 0.894 & 0.163 \\
& \textbf{RefSift-GS} & \textbf{28.83} & \textbf{0.905} & \textbf{0.150} \\
\midrule

\multirow{2}{*}{$10\%$}
& Dense & 28.07 & 0.899 & 0.178 \\
& \textbf{RefSift-GS} & \textbf{29.11} & \textbf{0.907} & \textbf{0.148} \\
\bottomrule
\end{tabular}
\captionof{table}{Five-scene means for view-specific suitcases on LOM low-light. Dense uses every reference pixel.}
\label{tab:transient_objects}
\end{minipage}\par\medskip

\subsection{Distractors in the Low-Light Observations}

We place suitcases in 11 of 22 low-light training views of \textit{buu},
covering about $10\%$ of each image. With the same Mild references, poses,
initialization, and three clean test views, RefSift-GS reaches $24.52$ dB
versus $18.96$ dB for dense supervision at 10k (seed 42). Reliability
weighting still applies only to the references.

\FloatBarrier
\twocolumn[{%
\section{Detailed Reliability Evaluation}
\label{sec:supp_new_reliability}

Tables~\ref{tab:supp_new_reliability} and~\ref{tab:reliability_quality} report per-scene and aggregate reliability. Contaminated pixels are the positive
class, and the evaluated mismatch score is one minus the corresponding
reliability. Metrics are first averaged over training reference views within
each scene. The synthetic masks are used only by this offline evaluation.

\begin{center}\begin{minipage}{\textwidth}
\centering
\small
\setlength{\tabcolsep}{2.5pt}
\begin{tabular}{llcccccc}
\toprule
Region & Field
& \textit{buu} & \textit{chair} & \textit{sofa}
& \textit{bike} & \textit{shrub} & Mean \\
\midrule
\multirow{4}{*}{All pixels}
& RGB residual & 0.914/0.982 & 0.872/0.950 & 0.949/0.991 & 0.533/0.828 & 0.786/0.931 & 0.811/0.936 \\
& DINO semantic & 0.857/0.983 & 0.858/0.981 & 0.871/0.983 & 0.382/0.658 & 0.942/0.992 & 0.782/0.919 \\
& RefGuard & 0.957/0.994 & 0.949/0.992 & 0.965/0.995 & 0.596/0.799 & 0.967/0.995 & 0.886/0.955 \\
& Final reliability & 0.956/0.994 & 0.949/0.992 & 0.965/0.995 & 0.599/0.800 & 0.967/0.995 & \textbf{0.887/0.955} \\
\midrule
\multirow{3}{*}{PG-applicable}
& RefGuard & 0.106/0.947 & 0.167/0.925 & 0.005/0.968 & 0.775/0.788 & 0.026/0.847 & 0.216/0.895 \\
& Rendered PG-Trust & 0.086/0.885 & 0.152/0.903 & 0.005/0.945 & 0.686/0.748 & 0.024/0.725 & 0.191/0.841 \\
& Final reliability & 0.118/0.951 & 0.192/0.932 & 0.008/0.969 & 0.780/0.793 & 0.028/0.855 & \textbf{0.225/0.900} \\
\bottomrule
\end{tabular}
\captionof{table}{Per-scene direct reliability evaluation on LOM low-light with Mild
contamination. Each cell reports AUPRC/AUROC. PG-applicable denotes
geometrically supported pixels in the ambiguous RefGuard interval.}
\label{tab:supp_new_reliability}
\end{minipage}\end{center}
}]

\begin{table}[!htb]
\centering
\small
\setlength{\tabcolsep}{2pt}
\begin{tabular*}{\columnwidth}{@{\extracolsep{\fill}}llcc@{}}
\toprule
Region & Field & AUPRC$\uparrow$ & AUROC$\uparrow$ \\
\midrule
\multirow{4}{*}{All pixels}
& RGB residual & 0.811 & 0.936 \\
& DINO semantic & 0.782 & 0.919 \\
& RefGuard & 0.886 & \textbf{0.955} \\
& Final reliability & \textbf{0.887} & \textbf{0.955} \\
\midrule
\multirow{3}{*}{PG-applicable}
& RefGuard & 0.216 & 0.895 \\
& Rendered PG-Trust & 0.191 & 0.841 \\
& Final reliability & \textbf{0.225} & \textbf{0.900} \\
\bottomrule
\end{tabular*}
\caption{Direct reliability evaluation on LOM low-light with Mild
contamination. PG-applicable is the geometrically supported uncertain region.}
\label{tab:reliability_quality}
\end{table}

\subsection{Per-Scene PG-Trust Ablation}

Table~\ref{tab:supp_new_pgtrust_scene} expands Stage II of the component
ablation. Full PG-Trust improves PSNR over Full RefGuard on four of the five
scenes, while the larger gains on \textit{buu} and \textit{chair} outweigh
the reduction on \textit{sofa}. Sparse or conflicting cross-view seeds may
attenuate useful detail, which is one possible explanation for the
scene dependence. The five-scene mean LPIPS changes from $0.250$ with
RefGuard to $0.251$ with PG-Trust.

\begin{table}[!htb]
\centering
\small
\setlength{\tabcolsep}{4.0pt}
\begin{tabular}{lrrr}
\toprule
Scene & Full RefGuard & Full PG-Trust & $\Delta$ PSNR \\
\midrule
\textit{buu} & 23.26 & 24.19 & +0.93 \\
\textit{chair} & 22.48 & 24.79 & +2.31 \\
\textit{sofa} & 26.27 & 25.47 & -0.80 \\
\textit{bike} & 19.35 & 19.40 & +0.05 \\
\textit{shrub} & 19.17 & 19.18 & +0.01 \\
\midrule
Mean & 22.11 & 22.60 & +0.49 \\
\bottomrule
\end{tabular}
\caption{Per-scene PSNR for Full RefGuard and Full PG-Trust on LOM
low-light under Moderate contamination.}
\label{tab:supp_new_pgtrust_scene}
\end{table}

\begin{table}[!htb]
\centering
\small
\setlength{\tabcolsep}{2pt}
\begin{tabular}{@{}llrrr@{}}
\toprule
Condition & Supervision & PSNR$\uparrow$ & SSIM$\uparrow$ & LPIPS$\downarrow$ \\
\midrule
\multirow{2}{*}{Clean} & Dense & \textbf{29.66} & 0.914 & \textbf{0.139} \\
& RefSift-GS & 29.56 & \textbf{0.915} & 0.141 \\
\midrule
\multirow{3}{*}{Moderate} & Dense & 18.63 & 0.775 & 0.308 \\
& RefSift-GS & 22.60 & 0.843 & 0.251 \\
& Oracle mask
& \textbf{23.14} & \textbf{0.855} & \textbf{0.235} \\
\bottomrule
\end{tabular}
\caption{Clean-reference retention and oracle-mask upper bound on LOM
low-light, averaged over five scenes. Oracle-mask supervision is used only as
an offline diagnostic.}
\label{tab:supp_new_clean_oracle}
\end{table}

\subsection{Multi-Seed Stability of PG-Trust}

At 10k, PG-Trust improves five-scene mean PSNR over RefGuard by $0.47$ to
$0.51$ dB across the three seeds (Table~\ref{tab:pgtrust_seed_stability}).

\begin{table}[!htb]
\centering
\small
\setlength{\tabcolsep}{4.0pt}
\begin{tabular}{lrrr}
\toprule
Seed & Full RefGuard & Full PG-Trust & $\Delta$ PSNR \\
\midrule
42 & 22.05 & 22.52 & +0.47 \\
43 & 22.11 & 22.60 & +0.49 \\
44 & 22.17 & 22.68 & +0.51 \\
\midrule
Mean $\pm$ std
& $22.11\pm0.06$
& $22.60\pm0.08$
& $\mathbf{+0.49\pm0.02}$ \\
\bottomrule
\end{tabular}
\caption{Three-seed stability of PG-Trust on LOM low-light under Moderate contamination at $10{,}000$ iterations. Each seed entry is a five-scene mean; the last row reports the mean and sample standard deviation across seeds.}
\label{tab:pgtrust_seed_stability}
\end{table}

\subsection{Reliability over Training}

On the five LOM low-light scenes with Mild contamination, we compare
RefGuard at 1k and 10k iterations using offline reference-contamination
masks. In this training-stage diagnostic, AUPRC increases from $0.917$ to
$0.936$. To measure recovery, we track valid reference pixels whose combined
RefGuard and PG-Trust supervision weight is at most $0.5$ at 1k. Of these
pixels, $80.4\%$ have weight above $0.5$ at 10k. Once reference supervision
starts at 1k, the model recomputes the detached weights for each sampled
view. A positive weight floor retains a training signal at low reliability.

The applicability mask in Table~\ref{tab:supp_new_reliability} covers
$20.7\%$ of the evaluated pixels. Separately, during training, PG-Trust
attenuates the RefGuard weight by more than $1\%$ on $20.64\%$ of sampled
reference pixels. We observe attenuation across all 160 training views.
The weights scale the reconstruction loss and are not calibrated
probabilities. Their effect on rendering therefore depends on the size
and location of the weight changes as well as the pixel ranking measured
by AUPRC.

\subsection{Frozen-Model Probes}

We evaluate the frozen model on 400 reference probes covering five scenes,
five views per scene, and 16 variants. The probes vary occluder size and
category (cats, people, plants, and suitcases), DINO feature similarity,
and texture scale (4 or 16 pixels). We measure average precision for
detecting the mismatched region. Of the 400 probes, 316 have a defined
average precision for each method. Averaging first within each variant
and then across the 16 variants gives an AUPRC of $0.659$ for RefGuard
and $0.580$ for DINO alone, a gain of $0.079$. RefGuard improves on 15 of the 16 variants and
in all three DINO-similarity groups. When the occluder covers at most $5\%$ of the image,
both detectors have low average precision and their scores are close.
These probes measure mismatch detection with fixed model parameters.

\FloatBarrier
\section{Implementation Details}
\label{sec:supp_new_implementation}

Our implementation builds on the Luminance-GS training pipeline and its 3DGS
renderer. Table~\ref{tab:supp_new_refguard_config} summarizes the core
RefGuard settings shared by both datasets. Frozen DINOv2 features are computed
online, and their cost is included in Appendix~\ref{sec:supp_new_efficiency}.

\begin{table}[!htb]
\centering
\small
\setlength{\tabcolsep}{3.0pt}
\begin{tabular}{@{}ll@{}}
\toprule
Setting & Value \\
\midrule
DINOv2 backbone & ViT-S/14 with registers \\DINOv2 features & Final intermediate block \\
Max. input side / patch & $350$ / $14$ pixels \\
Residual quantile / softness & $0.80$ / $0.15$ \\
Reliability floor / exponent & $0.02$ / $0.25$ \\
DINO threshold / softness & $0.35$ / $0.12$ \\
Calibration threshold / softness & $0.80$ / $0.05$ \\
\bottomrule
\end{tabular}
\caption{RefGuard and DINOv2 implementation settings shared by LOM and
Mip-NeRF360-varying.}
\label{tab:supp_new_refguard_config}
\end{table}

The shared 3DGS optimization uses batch size one, spherical harmonics degree
three, an SSIM weight of $0.2$, and Gaussian refinement from iteration $500$
to at most iteration $8{,}000$. Reliability maps are detached when supervising
scene appearance, while
the resulting reconstruction loss still propagates through the shared Gaussian
representation. Synthetic contamination masks are not loaded by the training
code.

Table~\ref{tab:supp_new_pg_config} reports the PG-Trust settings, which are
fixed within each dataset. The PG loss weight is $0.005$ on LOM and $0.001$
on Mip-NeRF360-varying. The auxiliary trust renderer is detached from
Gaussian geometry and opacity. The different start iterations and weights reflect the training lengths and image scales of the two datasets.

\begin{table}[!htb]
\centering
\small
\setlength{\tabcolsep}{2.5pt}
\begin{tabular*}{\columnwidth}{@{\extracolsep{\fill}}lcc@{}}
\toprule
Setting & LOM & Mip-varying \\
\midrule
Iterations & 10k & 7k \\
Downsampling factor & 1 & 8 \\
PG start / warm-up & 1k / 1k & 2k / 1k \\
Min.\ attenuation / blend & 0.90 / 1.00 & 0.95 / 0.50 \\
PG loss weight & 0.005 & 0.001 \\
Seed weights ($+/-$) & 1.00 / 1.00 & 1.00 / 0.25 \\
\midrule
Initial trust / learning rate & \multicolumn{2}{c}{0.95 / 0.01} \\
Geometric-support floor & \multicolumn{2}{c}{0.25} \\
Seed thresholds ($+/-$) & \multicolumn{2}{c}{0.85 / 0.25} \\
Gate thresholds & \multicolumn{2}{c}{$0.80$ / $[0.25,0.85]$ / $0.65$} \\
Gate softness & \multicolumn{2}{c}{0.04 / 0.08 / 0.10} \\
Visibility / min.\ seed ratio & \multicolumn{2}{c}{0.02 / 0.005} \\
\bottomrule
\end{tabular*}
\caption{PG-Trust settings. The lower block is shared. Gate parameters are ordered by mismatch, uncertainty and geometry.}
\label{tab:supp_new_pg_config}
\end{table}

\FloatBarrier
With mean reliability $\bar{M}_i=|\Omega_i|^{-1}\sum_{u\in\Omega_i}M_i^{\mathrm{RG}}(u)$, we compute the soft PG gates as
\begingroup
\begin{equation}
\label{eq:supp_pg_gates}
\begin{aligned}
g_i^{\mathrm{mis}}
&= \sigma\!\left(\frac{\tau_{\mathrm{mis}}-\bar{M}_i}{\beta_{\mathrm{mis}}}\right),
\\
U_i(u)
&= \sigma\!\left(\frac{M_i^{\mathrm{RG}}(u)-\tau_-}{\beta_U}\right)
   \sigma\!\left(\frac{\tau_+-M_i^{\mathrm{RG}}(u)}{\beta_U}\right),\\
H_i(u)
&= \sigma\!\left(\frac{\alpha_i^{\mathrm{enh}}(u)-\tau_G}{\beta_G}\right),
\\
G_i(u)
&= \eta_G+(1-\eta_G)H_i(u),\\
r(t)
&= \operatorname{clip}\!\left(\frac{t-t_0}{T_{\mathrm{warm}}},0,1\right).
\end{aligned}
\end{equation}
\endgroup
Here $t_0$ and $T_{\mathrm{warm}}$ denote the PG-Trust start iteration and
warm-up duration. $H_i$ is the unfloored geometric confidence used for negative
seed weighting, while $G_i$ is its floored counterpart used in the refinement
applicability. The threshold, softness, and floor parameters are listed in
Table~\ref{tab:supp_new_pg_config}.

A trust seed is active only when its trust
rendering alpha exceeds the visibility threshold and the visible seed ratio is
at least the listed minimum. During densification, duplicated and split
Gaussians copy their parent trust logit; pruning removes the corresponding
logit.

\subsection{Local Hyperparameter Sensitivity}

We perturb the RGB residual quantile, the DINO threshold, and the PG loss
weight by $\pm10\%$ on the five LOM scenes with Moderate contamination.
We use seed 42 and evaluate at a fixed 10k checkpoint. Across the tested
settings, the largest absolute changes from the default five-scene means
are $0.012$ dB in PSNR, $0.016$ in SSIM, and $0.009$ in LPIPS.

\FloatBarrier
\par\noindent\begin{minipage}{\columnwidth}
\section{Efficiency}
\label{sec:supp_new_efficiency}

Table~\ref{tab:supp_new_internal_efficiency} reports the additional training
cost of reliability-aware reference supervision.
On the same RTX 3090, adding PG-Trust to RefGuard increases training time
from 6.55 to 7.45 minutes and peak memory from 1.77 to 1.82 GB. These increments of
0.90 minutes and 0.05 GB apply during training. Inference uses the base
Gaussian renderer.

\par\medskip\begingroup
\centering
\small
\begin{tabular*}{\columnwidth}{@{\extracolsep{\fill}}lrrr@{}}
\toprule
Variant & Min$\downarrow$ & Peak GB$\downarrow$ & FPS$\uparrow$ \\
\midrule
No-filter & 5.25 & 1.68 & 242.6 \\
RefGuard & 6.55 & 1.77 & 248.4 \\
RefSift-GS & 7.45 & 1.82 & 241.6 \\
\bottomrule
\end{tabular*}
\captionof{table}{Training time (minutes), peak memory and rendering speed on LOM low-light with Moderate
contamination using the same RTX 3090.}
\label{tab:supp_new_internal_efficiency}
\endgroup
\end{minipage}\par

\FloatBarrier
\section{Additional Reference-Supervision Baselines}
\label{sec:supp_residual_trimming}

\subsection{Residual Trimming at the Final Checkpoint}

We further compare with a robust baseline that retains the $80\%$ of reference pixels with the smallest detached RGB residuals in each view and applies the same stop-gradient replacement objective. Table~\ref{tab:supp_residual_trimming} reports fixed-final results using the same contaminated references and training budgets as RefSift-GS. Residual trimming improves PSNR over dense supervision in all three settings, confirming that robust reference weighting is useful. RefSift-GS nevertheless performs better across all reported metrics. On LOM overexposure, the PSNR improvement from residual trimming does not extend to SSIM or LPIPS, indicating that residual-only selection is less reliable when illumination strongly affects photometric residuals. The Mip-NeRF360-varying row uses the same Severe contamination as the main matched comparison.

For LOM, we return to the runs selected for Table~1, retain each scene's
seed, and read all metrics at 10k on the same held-out views.
RefSift-GS exceeds dense supervision by $2.70$ dB under low light and
$1.84$ dB under overexposure at this fixed endpoint.

\begin{table}[!htb]
\centering
\small
\setlength{\tabcolsep}{3.0pt}
\begin{tabular}{@{}llc@{}}
\toprule
Condition & Method & PSNR/SSIM/LPIPS \\
\midrule
\multirow{3}{*}{LOM low}
& Dense & 19.82/0.809/0.263 \\
& Residual trimming & 22.35/0.824/0.262 \\
& \textbf{RefSift-GS} & \textbf{22.52/0.843/0.234} \\
\midrule
\multirow{3}{*}{LOM over}
& Dense & 19.43/0.807/0.265 \\
& Residual trimming & 20.83/0.680/0.407 \\
& \textbf{RefSift-GS} & \textbf{21.27/0.834/0.246} \\
\midrule
\multirow{3}{*}{Mip-varying}
& Dense & 18.71/0.708/0.274 \\
& Residual trimming & 20.85/0.736/0.243 \\
& \textbf{RefSift-GS} & \textbf{21.57/0.747/0.237} \\
\bottomrule
\end{tabular}
\caption{Fixed-final comparison under Mild contamination on LOM and Severe contamination on Mip-NeRF360-varying. LOM uses the 10k
endpoints of the runs selected for Table~1, evaluated on the same held-out views used for selection. Mip-NeRF360-varying uses a fixed
7k checkpoint on \textit{bicycle}, \textit{garden}, and \textit{counter}.}
\label{tab:supp_residual_trimming}
\end{table}

\subsection{Color Correction and Adaptive Reference Masking}

We estimate an exposure and color correction from the reference images,
apply it to the low-light observations, and reconstruct using 3DGS.
This uses appearance information from the references while retaining the
observed image content. Both approaches in the five-scene comparison in
Table~\ref{tab:supp_reference_controls} use the same inputs, split, and
checkpoint-selection rule.

In the single-scene comparison, we adapt the WildGaussians mask to weight
reference supervision. The two methods see the same references and test
views and use the same checkpoint-selection rule. On \textit{buu},
RefSift-GS improves PSNR by $2.50$ dB over this reference-mask adaptation.

\begin{table}[!htb]
\centering
\small
\begin{tabular*}{\columnwidth}{@{\extracolsep{\fill}}lrrr@{}}
\toprule
Method & PSNR $\uparrow$ & SSIM $\uparrow$ & LPIPS $\downarrow$ \\
\midrule
\multicolumn{4}{@{}l}{\textit{Five-scene mean, LOM low-light, Mild}} \\
Color correction + 3DGS & 20.28 & -- & -- \\
RefSift-GS & 23.62 & -- & -- \\
\midrule
\multicolumn{4}{@{}l}{\textit{Single scene, LOM low-light, buu, Mild}} \\
WildGaussians mask & 23.24 & 0.867 & 0.2821 \\
RefSift-GS & 25.74 & 0.919 & 0.164 \\
\bottomrule
\end{tabular*}
\caption{Two alternative uses of the normal-exposure references. The
five-scene correction comparison reports PSNR (dB). The single-scene
comparison evaluates the reference-mask adaptation of WildGaussians.}
\label{tab:supp_reference_controls}
\end{table}

\section{Sensitivity to Reference Camera Poses}
\label{sec:supp_reference_pose}

For the sofa capture, COLMAP registers the independent handheld trajectories in a common frame. Each reference supervises a render at its own pose. We perturb only the 20 reference camera poses,
keeping the low-light observation poses, initialization, and 14 clean test
views fixed. Translation magnitudes are percentages of the radius of the
training-camera trajectory. To isolate reference-pose sensitivity, this
diagnostic evaluates the base RefSift-GS configuration without the 2k low-light
warm-up anchor used in the unified real-capture protocol of
Appendix~\ref{sec:supp_real_capture}. At seed 42 and 10k iterations, PSNR ranges from
$16.30$ to $16.58$ dB across the three settings. SSIM decreases and LPIPS
increases at both perturbation levels (Table~\ref{tab:supp_reference_pose}).

\par\smallskip\noindent\begin{minipage}{\columnwidth}
\centering
\small
\begin{tabular*}{\columnwidth}{@{\extracolsep{\fill}}lrrr@{}}
\toprule
Rotation / translation & PSNR $\uparrow$ & SSIM $\uparrow$ & LPIPS $\downarrow$ \\
\midrule
Unperturbed & 16.34 & 0.7212 & 0.5004 \\
$0.5^\circ$ / $0.5\%$ & 16.58 & 0.6837 & 0.5495 \\
$1^\circ$ / $1\%$ & 16.30 & 0.6719 & 0.5711 \\
\bottomrule
\end{tabular*}
\captionof{table}{RefSift-GS on the handheld sofa capture with perturbed reference
poses. Each row uses the same observation and test cameras under the base
configuration without the 2k low-light warm-up anchor.}
\label{tab:supp_reference_pose}
\end{minipage}\par

\begin{figure*}[!tp]
\begin{minipage}{\textwidth}
\section{RealRef-15: Real-World Handheld Captures}
\label{sec:supp_real_capture}
\noindent\begin{minipage}[t]{\dimexpr(\textwidth-\columnsep)/2\relax}
\textbf{Capture and registration.} The \realSceneCount{} handheld captures include \realIndoorCount{} indoor and \realOutdoorCount{} outdoor scenes. Three independent videos per capture provide 20 clean low-light training views, 20 normally exposed references with a physical occluder, and 14 clean test views at novel poses (\realTestCount{} in total, $960\times540$). COLMAP registers the 40 training frames jointly, then localizes the test cameras against the fixed model. All methods share training poses, intrinsics, initial points and test views. Captures 07, 08, and 13 each show a mechanical keyboard with a different occluder.
\end{minipage}\hfill
\begin{minipage}[t]{\dimexpr(\textwidth-\columnsep)/2\relax}
\textbf{Training and evaluation.} We fix seed 42 and the 10k endpoint. Native baselines use low-light observations. Both $\dagger$ baselines and RefSift-GS also use the references at their own poses. RefSift-GS caches reference-pose anchors after 2k low-light steps, then uses references for 8k steps (anchor weight $0.4$, transition $[0.4,0.6]$, adaptive gate off). This configuration is held fixed across all \realSceneCount{} scenes. We average views within scenes, then weight scenes equally. RefSift-GS ranks first by PSNR on \realPsnrWins{} of \realSceneCount{} captures. It gains $5.69/7.08$ dB over Luminance-GS$^\dagger$ on the bicycle/bins. Native Luminance-GS leads on captures 12 and 15.
\end{minipage}
\par\medskip
\centering
\includegraphics[width=\textwidth]{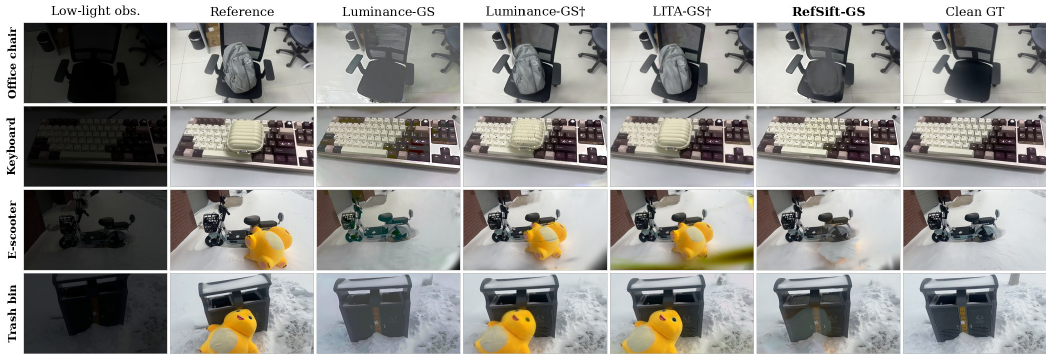}
\captionof{figure}{Captures 06, 07, 09, and 10, from top to bottom. Each row shows a low-light input, an occluded reference, four held-out renders (Luminance-GS, Luminance-GS$^\dagger$, LITA-GS$^\dagger$, RefSift-GS) and the clean test image. The dense baselines reproduce the backpack, beige case or yellow toy at the new viewpoint.}
\label{fig:supp_real10_qualitative}

\par\medskip
\begingroup
\centering
\small
\setlength{\tabcolsep}{3.0pt}
\begin{tabular*}{\textwidth}{@{\extracolsep{\fill}}lccccc@{}}
\toprule
Scene & Luminance-GS & LITA-GS & Luminance-GS$^\dagger$ & LITA-GS$^\dagger$ & \textbf{RefSift-GS} \\
\midrule
\realCaptureRows
\midrule
\textbf{Mean (\realSceneCount)} & \realLum{\meanCell} & \realLita{\meanCell} & \realLumDense{\meanCell} & \realLitaDense{\meanCell} & \realOurs{\meanBestCell} \\
\bottomrule
\end{tabular*}
\captionof{table}{Per-scene PSNR (dB) $\uparrow$ / SSIM $\uparrow$ / LPIPS $\downarrow$ across
all \realSceneCount{} RealRef-15 captures (14 clean test views per scene, seed 42,
fixed 10k iterations). Scenes 09 and 10 are outdoors. Bold marks the best value per metric in each row.}
\label{tab:supp_real10_per_scene}
\endgroup
\end{minipage}
\end{figure*}

\fi

\end{document}